# Feasibility-guided inverse design of pressure-tunable interlocking structures using random forest

Jiawen Xu [a], Guohui Wang [b], Run Lin [a], Oana R Ghita [a], Xijin Hua [a,*]

[a] *Department of Engineering, Faculty of Environment, Science and Economy, University of Exeter, Exeter EX4 4QF, UK*
[b] *The School of Mechanical Engineering and Automation, Shanghai University, Shanghai 200444, China*

ABSTRACT

Structures with tunable mechanical properties enable adaptive load bearing and energy absorption, yet their inverse design remains challenging because structural parameters, confinement conditions, and mechanical responses are coupled through nonlinear and many-to-one relationships. These difficulties are amplified in small-data settings, where deep generative models are hard to train and often lack physical interpretability. Here, we propose a random-forest-guided inverse-design framework for tunable-stiffness interlocking structures under prescribed confinement conditions. A calibrated RF forward model identifies feasible design regions for a target stiffness band and generates diverse candidate structures through likelihood-guided sampling, avoiding direct learning of a nonunique response-to-design mapping. Using fewer than 250 finite-element-generated geometry–pressure samples, the framework demonstrates improved sample efficiency, feasible-design ranking, and design-space coverage compared with genetic algorithms and covariance matrix adaptation evolution strategies. PDP, SHAP, and interaction analyses reveal how pressure and geometry jointly control stiffness accessibility and regime transitions. Additional finite element analyses show that increasing confinement activates inter-particle contacts, promotes particle rearrangement, enhances frictional dissipation, and forms connected force-transmission pathways, thereby increasing stiffness, peak force, and energy absorption. The calcaneal offloading example further demonstrates the framework's potential for application-oriented design of adaptive load-bearing and energy-absorbing systems.

## 1. Introduction

Architected materials that combine high load-bearing capacity with tunable stiffness or energy-absorption performance are increasingly needed for impact mitigation, adaptive structural components, and related applications [1,2]. However, conventional lattice architectures and uniform foams often struggle to achieve large stiffness modulation without sacrificing mechanical robustness [3–6]. This limitation has motivated growing interest in architected material systems that achieve adaptability through internal mechanisms, enabling stiffness and energy-absorption tuning while preserving load-bearing capacity [7–9]. Among these systems, pressure-regulated interlocking granular architectures have attracted increasing interest for applications requiring reversible stiffness adaptation, such as wearable protection, adaptive manipulation, and customized orthotic devices.

Among the strategies proposed to achieve such adaptability, interlocking granular systems are particularly effective because they enable confinement-controlled transitions between soft and rigid mechanical states. Mechanistically, these systems consist of discrete particles whose collective response is governed by contact interactions and frictional constraints [10,11]. Under external confinement, the assemblies undergo a jamming transition in which a load-bearing contact network forms, producing a solid-like mechanical response [12,13]. Although the jamming mechanism is well established, designing interlocking granular structures with prescribed mechanical performance remains challenging because the macroscopic response is jointly governed by particle geometry, confinement pressure, and evolving contact networks [10,14].

This challenge is compounded by the fact that most previous studies have focused on forward characterization under simplified loading conditions, such as uniaxial compression or three-point bending [7,15,16]. Parametric investigations commonly vary geometric or material parameters and correlate them with measured stiffness or strength. Although these studies provide trend-level insights, they offer limited guidance for systematic design [17,18]. More critically, comparatively little attention has been given to inverse design, in which prescribed mechanical behaviors are used to identify structural configurations. The role of external confinement in governing mechanical performance in interlocking granular architectures therefore remains insufficiently rationalized. In particular, it remains unclear whether confinement-stiffness relations are linear, nonlinear, or threshold dominated, and how confinement sensitivity depends on geometric parameters [19,20]. These coupled effects regulate contact activation and force transmission, yet their influence on macroscopic response has not been systematically resolved. Consequently, identifying structural configurations that satisfy prescribed stiffness or energy-absorption requirements still relies largely on iterative trial-and-error design. Addressing these issues requires a framework that links confinement and structural design to mechanical response while retaining physical interpretability.

* Corresponding author.
*E-mail address:* x.hua@exeter.ac.uk (X. Hua).

In many applications, mechanical responses such as stiffness, energy absorption, and bending behavior must be tunable over a prescribed confinement range, yet identifying structural configurations that satisfy such variable performance requirements remains challenging [21–23]. For interlocking granular systems, the design space is large because particle geometry, packing arrangement, applied confinement, and loading mode are strongly coupled. Conventional trial-and-error design therefore becomes inefficient and costly, particularly when multiple performance objectives must be satisfied simultaneously [24]. Exhaustive numerical exploration or experimental testing of this high-dimensional coupled space is impractical. These considerations motivate an inverse-design framework that can connect target mechanical behaviors to feasible structural configurations while preserving access to the physical mechanisms governing pressure-tunable responses. Adaptive insole design is a representative application in which localized plantar pressure beneath the calcaneal region should be reduced while surrounding regions maintain sufficient support and energy absorption. This requirement naturally leads to a spatially graded stiffness design problem, making calcaneal off-loading a suitable demonstration case for the proposed inverse-design framework.

Data-driven approaches have recently become useful tools in computational mechanics and architected materials [25–30]. Rather than replacing physics-based modeling, machine learning is increasingly used as a surrogate to accelerate forward evaluation, map nonlinear structure-property relationships, and support inverse design in high-dimensional design spaces. Existing machine-learning-assisted inverse-design strategies include direct inverse neural networks, tandem forward-inverse models, conditional generative models, surrogate-assisted evolutionary optimization, and library-based search over precomputed unit cells [31–46]. These approaches have been applied to programmable architected materials, including geometry-guided metamaterials, kirigami- and origami-based systems, acoustic metastructures, and manufacturable shell lattices [33–36].

Despite these advances, existing inverse-design strategies face important limitations for pressure-regulated interlocking granular architectures. Direct inverse models are efficient after training but are difficult to apply when the response-design relationship is nonunique. Tandem networks improve consistency by coupling inverse and forward models, but they still depend on neural-network training and do not directly expose feasible design regions. Conditional generative models can produce multiple candidates for a prescribed response, but they usually require large datasets, careful hyperparameter tuning, and substantial training effort. Surrogate-assisted evolutionary algorithms are flexible, but they may require many evaluations to locate fragmented feasible regions. Library-based search is robust but remains constrained by the predefined candidate library.

These considerations motivate the use of a random forest (RF) model in the present study. The choice is not based on the novelty of RF as a machine-learning algorithm, but on its suitability for the specific inverse-design problem considered here: nonlinear and nonunique pressure-dependent mechanical responses, limited FE-generated training data, and the need to identify feasible parameter regions rather than a single deterministic inverse solution. RF models are robust for nonlinear tabular data, require relatively limited hyperparameter tuning, and provide tree-based decision structures that can be interrogated to extract high-confidence feasible regions for likelihood-guided candidate generation [47–51].

Building on these considerations, this work develops an RF65-based inverse-design framework for interlocking granular architectures under prescribed confinement conditions. The framework employs a compact geometric parameterization that directly captures the key structural features governing the mechanical response, while remaining readily extensible to higher-dimensional design spaces through preprocessing techniques such as clustering-based dimensionality reduction [52]. Instead of relying on exhaustive parameter sweeps, the trained RF surrogate is used to identify structural configurations that satisfy target mechanical responses over a specified pressure range. Beyond inverse mapping, the RF model is used to examine how confinement and structural parameters jointly govern stiffness modulation and load transfer, providing mechanistic insight into confinement-induced stiffening in interlocking granular systems.

The remainder of this paper is organized as follows. Section 2 introduces the interlocking granular design space, the finite-element (FE) framework for data generation, and the construction of the RF-based surrogate model. Section 3 presents the RF-guided inverse-design results, including performance evaluation, physics-guided interpretability analyses, application to zonal stiffness design for calcaneal off-loading, and FE investigation of confinement-induced stiffening mechanisms. Section 4 concludes the paper.

## 2. Methodology

The interlocking three-dimensional hollow-unit architecture considered in this study consists of hollow interlocking particles encapsulated within a polyethylene membrane and assembled into a flexible fabric, as illustrated in Fig. 1. Without external confinement, the structure remains highly compliant and can conform to complex geometries because contact constraints among neighboring particles are limited. When vacuum-induced confinement is applied, particle rearrangement and interfacial contact activation promote the formation of load-bearing force-transmission pathways, resulting in pressure-induced stiffening and enhanced load-bearing capacity. To examine the coupled effects of geometric parameters and confinement conditions on mechanical response, a high-fidelity FE model is constructed to generate mechanical-response data over prescribed geometric and pressure ranges. These data are then used in a data-driven inverse-design framework to quantify the roles of key structural parameters and support application-oriented structure selection.

### *2.1. Finite element model*

To generate the dataset required for stiffness prediction and inverse design, numerical simulations were performed over a prescribed range of confining pressures. Within the pressure regime considered, the mechanical response of the assembly is governed primarily by pressure-induced particle rearrangement and contact activation, while elastic deformation of the PA12 particles remains negligible. The collective response under confining pressure was simulated using the explicit finite element solver LS-DYNA R13.1.0 (Ansys, Canonsburg, PA, USA), which is well suited for resolving contact-dominated mechanics and jamming phenomena in complex three-dimensional systems.

The CAD geometries used for experimental fabrication were imported directly into LS-DYNA to construct the corresponding numerical models, ensuring geometric consistency between simulations and experiments (Fig. 2). The particle geometries were meshed in HyperMesh 2022.3 (Altair Engineering, Troy, MI, USA) using a uniform element size of 0.25 mm. This discretization was selected to maintain consistent contact behavior across parameter combinations and reduce mesh-dependent artifacts in force evaluation. Mesh-sensitivity analyses were conducted to confirm this resolution, with details and results provided in Appendix A. The finalized particle meshes were exported in LS-DYNA format and assembled into full dual-faced chain-mail structures for subsequent simulations.

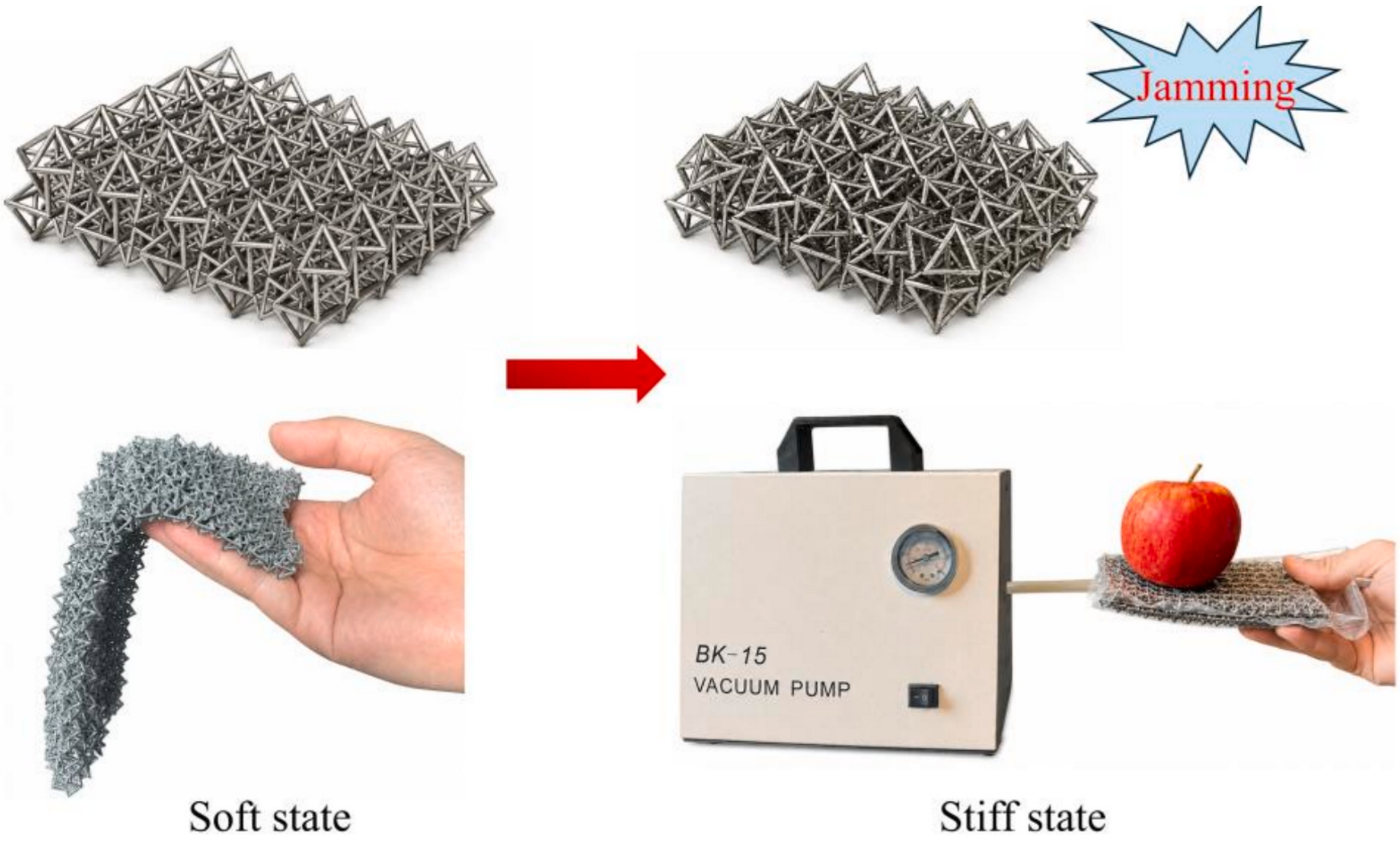

**Fig. 1.** Pressure-induced transition of the polyethylene-encapsulated interlocking granular architecture from a flexible state to a stiff load-bearing state.

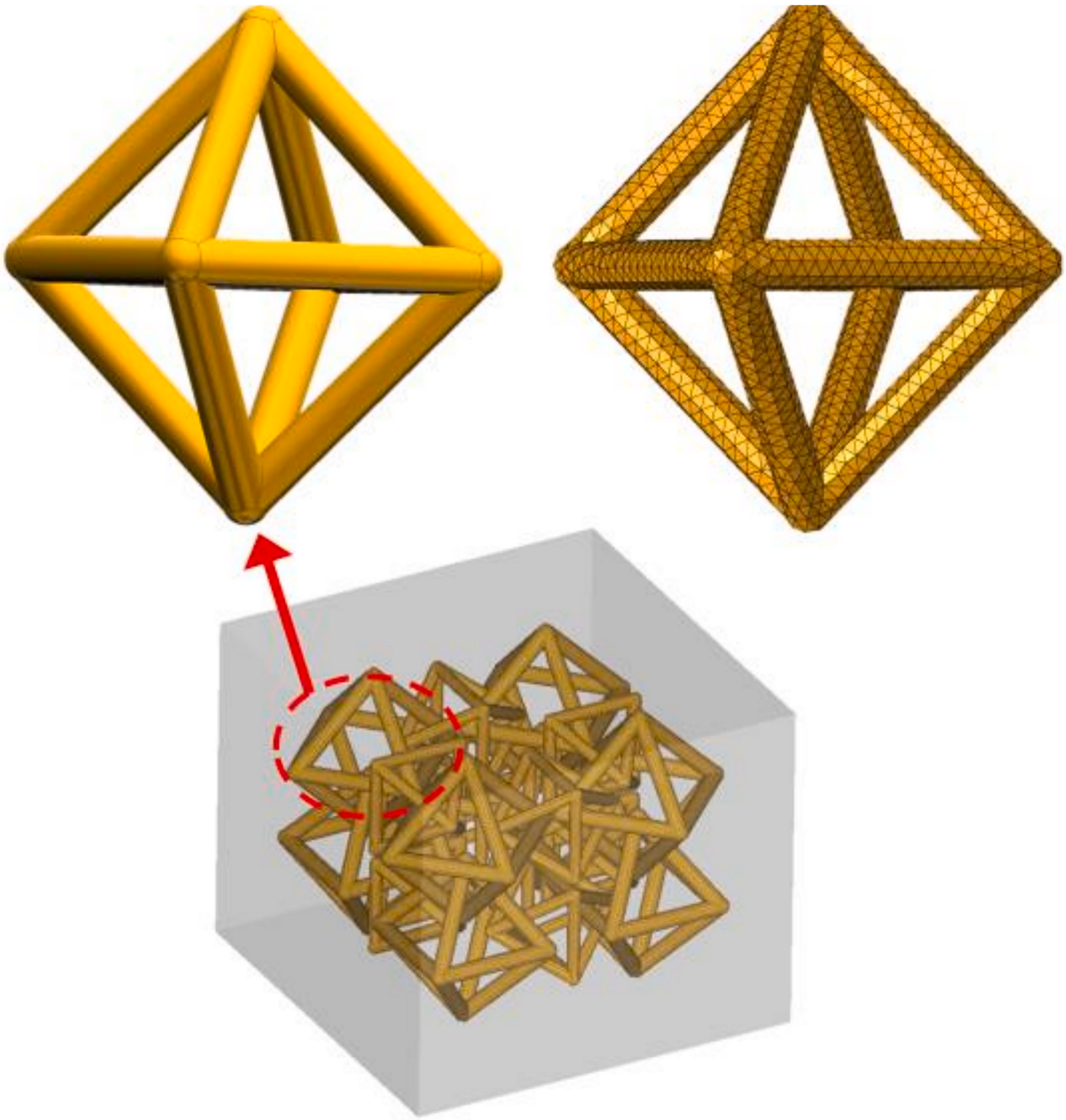

**Fig. 2.** Geometry and finite element model of the tunable-stiffness structure.

To reproduce the intended undeformed configuration, all particles were initially positioned without mutual contact, preventing artificial preload or constraint effects before confinement was applied. The particles were assigned the elastic properties of PA12 ($p = 930$ kg $m^{-3}$, $E = 1.7$ GPa, $\nu = 0.35$), while the confining membrane was modeled as a thin polyethylene film ($E = 0.3$ GPa, thickness = 0.07 mm). In experiments, the polyethylene membrane is highly compliant and conforms to the particle surfaces without contributing measurable stiffness. Consistent with this behavior, the membrane in the simulations serves only to transmit the applied confining pressure. Pressure was applied uniformly to the outer surface of the membrane, and the same membrane model was used across all simulations to ensure consistent boundary conditions.

Contact interactions between particles were modeled using LS-DYNA's automatic single-surface contact formulation. Normal contact forces were computed using a penalty-based approach, while tangential interactions followed a Coulomb friction model representative of PA12 interfaces. The prescribed confining pressure was applied to the surrounding membrane and transmitted to the particles through LS-DYNA's standard pressure-loading formulation. The system was advanced using explicit time integration, allowing the particles to rearrange and evolve into a pressure-dependent jammed configuration. Movie S1 visualizes this confinement process, showing progressive particle rearrangement and contact activation leading to the equilibrated jammed configuration. Mechanical equilibrium was identified by monitoring the total kinetic energy and the number of active contacts and was considered achieved once both quantities fluctuated within a narrow band without systematic temporal trends (Fig. 3).

After the system equilibrated under the applied confinement, uniaxial compression was simulated with the lower platen fixed and the upper platen driven downward under displacement control. A loading velocity of 1 m s-1 was adopted to maintain computational efficiency [53]. The quasi-static nature of this loading condition was verified by the assessment reported in Appendix A, supporting consistency between numerical and experimental conditions.

In this study, the jammed state is defined as the equilibrated configuration immediately after confining pressure is applied. The overall dimensions of the assembly, including height, width, and length, were computed directly from particle coordinates in this state. For example, height was calculated as the difference between the average maximum and minimum z-coordinates of particles located at the top and bottom surfaces, respectively (Fig. 4(a)), with analogous procedures applied along the x- and y-directions. The simulated force-displacement responses agreed well with experimental measurements across all confining pressures (Fig. 4(b)), indicating that the numerical model captures the pressure-dependent jamming and load-bearing behavior of the assembly. To reduce the influence of initial particle rearrangement and contact accommodation, stiffness was extracted from the approximately linear portion of the force-displacement response within the 1–5% strain range. This range was used consistently across pressure levels to enable comparable evaluation of stiffness trends.

### 2.2. Feasibility-guided inverse design based on random forests

Designing mechanical structures that achieve prescribed stiffness responses over a specified pressure band requires an inverse-design strategy capable of accommodating nonlinear and inherently one-to-many relationships between structural parameters and mechanical performance, particularly under limited data availability. To address this challenge, we develop an inverse-design framework based on a calibrated RF forward model. Instead of training a separate inverse model, the framework interrogates the trained RF directly to identify regions of the design space with a high likelihood of satisfying the target performance criteria. High-confidence regions are extracted from individual decision trees in the forest as bounded parameter domains, hereafter referred to as tree boxes. These tree boxes collectively define a feasible subset of the design space from which candidate designs are generated. To efficiently explore the resulting feasible regions, Metropolis-Hastings sampling is performed within the extracted tree boxes, followed by a lightweight local refinement step to improve target satisfaction. Fig. 5 provides an overview of the complete workflow, which is organized into four stages: RF-based forward prediction (Step 1), tree-box extraction from the trained forest (Step 2), Metropolis-Hastings sampling with local refinement (Step 3), and identification of top-ranked candidates satisfying the prescribed stiffness requirements across the target pressure band (Step 4).

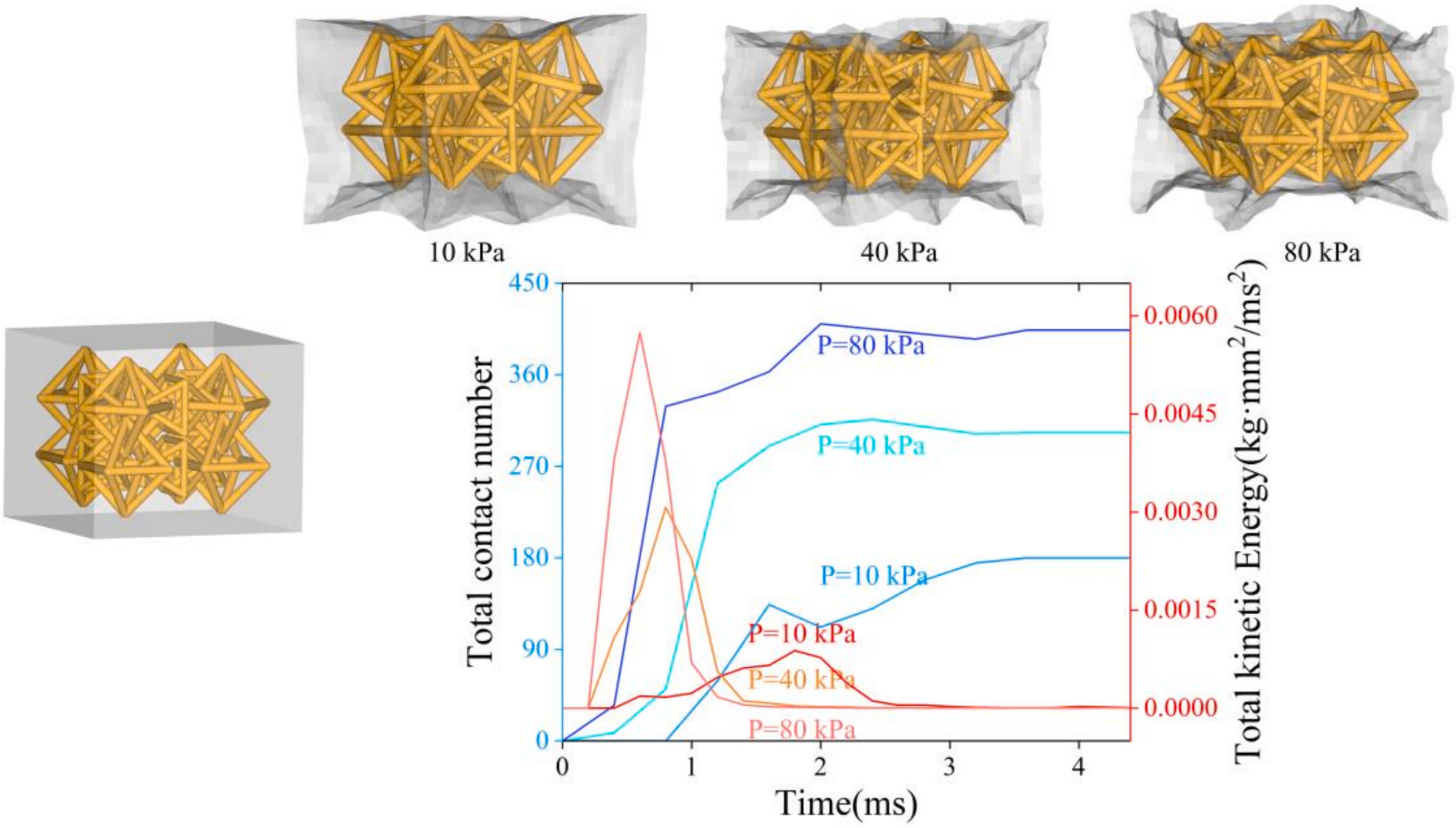

**Fig. 3.** Equilibrated configurations and equilibration dynamics of the tunable-stiffness structure under different confining pressures.

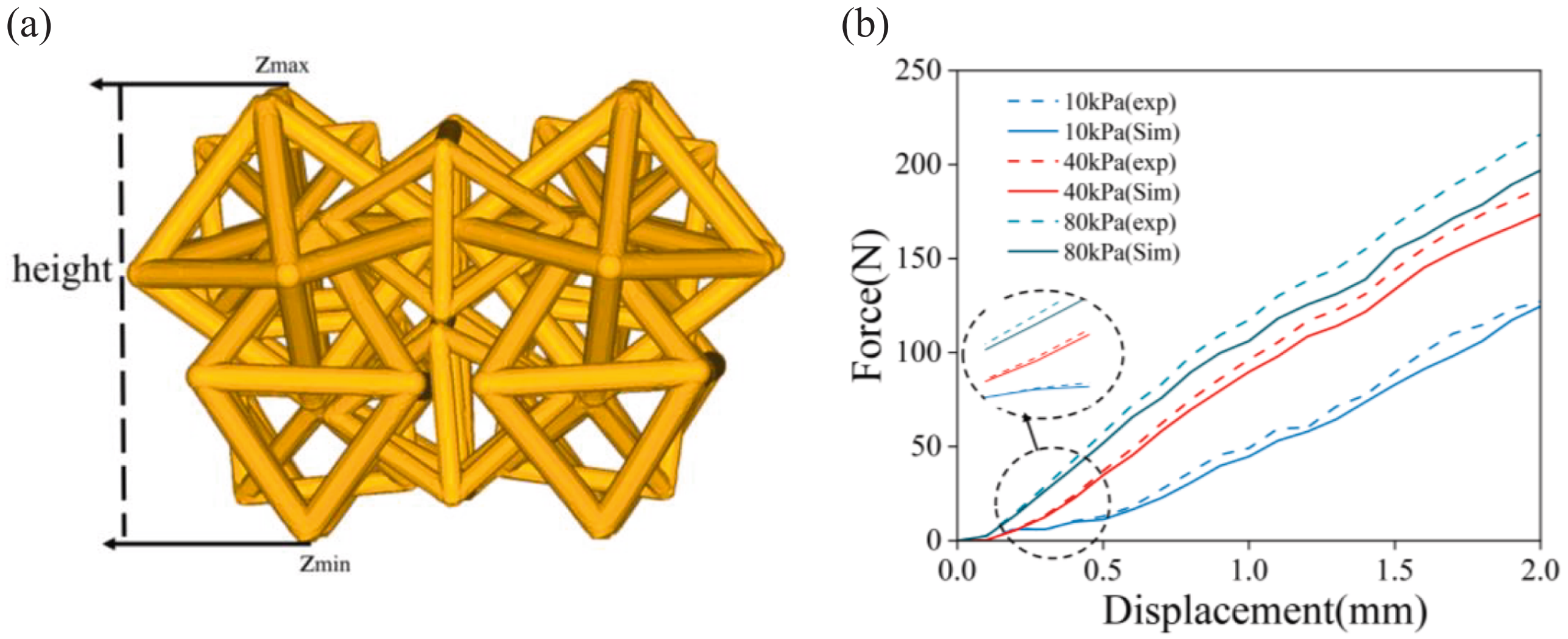

**Fig. 4.** (a) Definition of structural height from particle z-coordinates and (b) experimental and simulated force-displacement curves under different confining pressures.

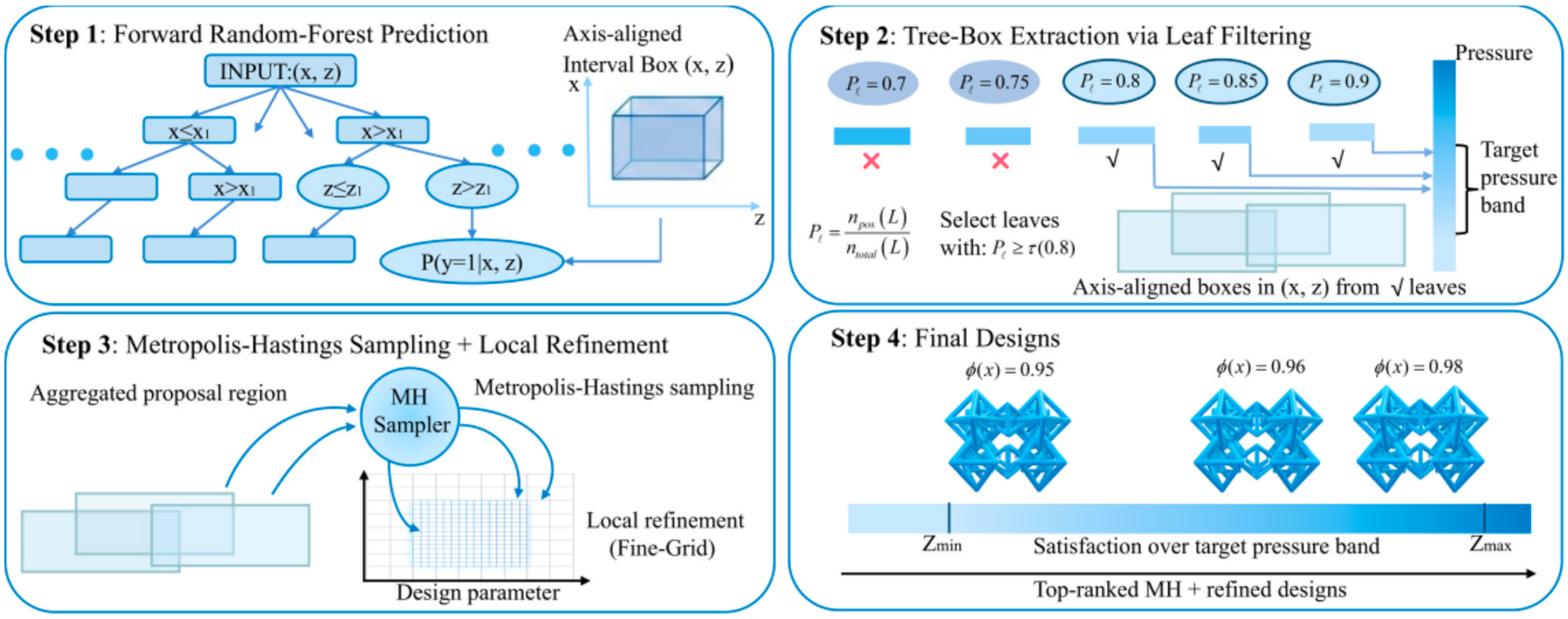

**Fig. 5.** Schematic overview of the proposed RF-guided inverse-design strategy based on tree-box extraction and likelihood-guided sampling.

### *2.2.1. Problem definition and target domain*

The functional response of metamaterials is denoted by $E(x, z)$, where $x$ denotes geometry parameters, $z$ denotes the confining pressure. In this work, the inverse design task is formulated under prescribed pressure conditions by converting the continuous stiffness response into a binary target label $y$ defined as

$$y = 1_{\{E(x,z) \in [E_{\min}, E_{\max}])\}} \tag{1}$$

where $1_{\{.\}}$ is the indicator function. Accordingly, $y = 1$ indicates that the stiffness response of a given design lies within a prescribed target range, while $y = 0$ corresponds to responses outside this range. This binary formulation reflects the practical design objective considered here, namely whether a structure satisfies a desired stiffness requirement under specified confinement conditions, rather than predicting an exact stiffness value.

The inverse design goal is to identify design configurations that satisfy the target criterion across a prescribed pressure domain $\Omega$. Specifically, we seek design parameters $x^*$ such that

$$\{x^* | y(x^*, z) = 1, \text{for } z \in \Omega\} \tag{2}$$

corresponding to designs that maintain the desired stiffness behavior throughout the target pressure interval. In this context, $\Omega$ represents the pressure band of interest, and the target satisfaction is evaluated exclusively within this domain. Structural responses outside $\Omega$ are not constrained in the present formulation, although the proposed framework can be readily extended to incorporate additional pressure intervals if needed.

Fig. 6 schematically illustrates the construction of the binary target label and the associated pressure domain. A design is assigned $y = 1$ if its stiffness-pressure response remains within the prescribed target band over the entire pressure interval $\Omega$.

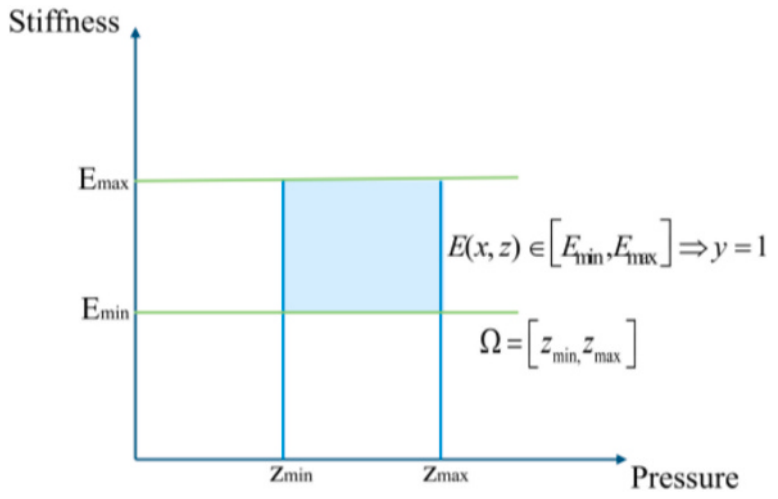

**Fig. 6.** Binary target-label construction over the prescribed pressure domain.

#### 2.2.2. Rf forward classifier

We employ an RF classifier to approximate the forward mapping $P(y = 1|x, z)$, providing robust and interpretable predictions for subsequent inverse design analysis[54]. The trained RF serves as a forward prediction model that predicts the outcome $y$ given design variables $x$ and pressure $z$. The input to the forest consists of the concatenated vector $(x, z)$, enabling the model to learn how stiffness satisfaction varies across the pressure domain. To prevent design leakage between training and validation sets, we apply a design-level, group-aware split such that all pressure samples associated with the same geometry remain within the same partition. To improve numerical stability during sampling, a lightweight sigmoid transformation is applied to the raw forest outputs.

Compared with neural-network-based forward models, the RF classifier enables rapid training and inference, requires only a small number of hyperparameters, and remains robust for small datasets. In addition, its transparent decision paths facilitate physical interpretation of stiffness satisfaction under confinement.

#### 2.2.3. Likelihood-guided inverse design via tree boxes

The interpretability of the RF further enables a likelihood-guided inverse design strategy without training a separate inverse model. By interrogating each decision tree in the trained forest, candidate regions of the design space that are likely to satisfy the target criterion within the pressure domain of interest are identified.

Each leaf node naturally defines an axis-aligned region in the design space together with a local empirical estimate of target satisfaction. For a given leaf node $\ell$, the empirical positive fraction can be computed as

$$P_\ell = n_\ell^+ / n_\ell \tag{3}$$

where $n_\ell^+$ and $n_\ell$ denote the numbers of target-satisfying samples and total samples routed to that leaf, respectively. In addition, the pressure-related decision interval $I_\ell^z$ is obtained by tracing the pressure splits along the root-to-leaf path, yielding the range of pressure values admitted by that leaf.

Leaves are retained if they satisfy two conditions: (i) the empirical positive fraction exceeds a confidence threshold; and (ii) the corresponding pressure interval intersects the target pressure band. Leaves whose pressure intervals do not overlap the target pressure band cannot produce feasible designs under the prescribed pressure conditions and are therefore discarded. The empirical positive fraction serves as a local, data-driven estimate of the likelihood that designs associated with the leaf satisfy the target criterion.

The threshold controls the trade-off between proposal-space coverage and expected reliability. A higher threshold yields fewer but more reliable tree boxes, whereas a lower threshold increases coverage at the expense of precision. Details on how the number of extracted boxes, per-tree statistics, and overall coverage vary with this threshold are provided in Appendix B.

For each retained leaf, tracing the selected decision path back to the root yields axis-aligned bounds on the design variables. The resulting region is denoted as a tree box $B_\ell$, defined by the intersection of all split constraints along the root-to-leaf path. Each tree box therefore represents a local high-confidence region in the design space, while $P_\ell$ provides a tree-level estimate of target satisfaction within that region. Aggregating tree boxes from all trees produces a structured, high-confidence proposal set that directly reflects the learned decision logic of the forest and forms the basis for the subsequent likelihood-guided sampling.

#### 2.2.4. Metropolis-hastings sampling with local refinement

Although the extracted tree boxes define feasible subregions of the design space, these regions are typically fragmented and non-uniformly distributed. To efficiently explore the aggregated proposal space, we employ a likelihood-guided inverse-sampling strategy that prioritizes designs with high predicted target satisfaction across the prescribed pressure domain.

After aggregating candidate tree boxes from all decision trees, each design $x$ is evaluated using a surrogate likelihood score defined as

$$\phi(x) = \frac{1}{|\Omega|} \sum_{z \in \Omega} P(y = 1|x, z) \tag{4}$$

Where $P(y = 1|x, z)$ is provided by the calibrated RF classifier. Here, $\phi(x)$ represents the expected fraction of pressures over which the design satisfies the target criterion, serving as a surrogate likelihood score rather than a true probabilistic density. This averaging avoids brittle threshold-based evaluations and provides a smooth measure of target satisfaction over the entire pressure interval $\Omega$.

The pressure domain is discretized using a uniform grid, and $\phi(x)$ is computed as the average calibrated probability over this grid. Metropolis-Hastings sampling is then performed within the aggregated tree-box regions using $\phi(x)$ as the target score. At each iteration, a candidate design $x'$ is proposed from a symmetric distribution centered at the current design $x$, and is accepted with probability

$$\alpha = \min\left(1, \frac{\phi(x')}{\phi(x)}\right) \tag{5}$$

This score-based sampling scheme balances exploitation of high-likelihood designs with exploration of diverse feasible regions, mitigating premature convergence caused by forest discretization.

To further improve ranking accuracy for top candidates, a lightweight local refinement step is applied after sampling. Specifically, the pressure grid is locally refined within the target band and the overlap score is recomputed. This yields a more accurate estimate of pressure grid locally and recomputes the overlap fraction, providing a more accurate estimate of $\phi(x)$ without retraining the surrogate model. Target satisfaction is quantified using the overlap score, defined as the fraction of discretized pressure points for which the predicted stiffness lies within the prescribed band. A design is considered successful if its overlap exceeds $\tau_{success} = 0.95$, ensuring robust satisfaction of the stiffness criterion across nearly the entire pressure range.

## 3. Results and discussion

### 3.1. Performance evaluation of rf-based inverse design

The pressure interval of 40–80 kPa was selected because it corresponds to a stable post-jamming confinement regime in which interlocking is sufficiently activated and the structure exhibits reliable stiffness regulation. This range is also compatible with the practical pressure-control conditions considered in the design scenario. The stiffness range of 1.5–3.0 MPa represents an intermediate target window, providing a practically relevant and nontrivial objective for evaluating the inverse-design framework.

#### 3.1.1. Accuracy and confidence structure of the RF surrogate

The tunable-stiffness structure is parameterized by two geometric variables: thickness, defined as the truss diameter, and factor, defined as the relative size ratio between geometrically similar interlocking particles of different scales (Fig. 7). These parameters capture two key geometric contributions to the mechanical response: thickness controls the member-level stiffness and load-bearing capacity of each particle, whereas factor regulates relative particle size, interlocking clearance, and contact topology between neighboring particles. The RF surrogate is therefore assessed by its predictive accuracy and by the structure of the induced likelihood field over the two-dimensional design space defined by thickness and factor. A total of 225 designs were generated using Latin hypercube sampling within the prescribed geometric bounds, with thickness ranging from 0.7–1.3 and factor ranging from 0.7–0.88. These bounds were selected to ensure manufacturability and feasible interlocking while covering a representative range of stiffness-tuning responses. Stiffness-pressure responses were then obtained from the validated FE model. Among these designs, 180 were used to train the surrogate model, while the remaining 45 were held out for testing. After discretizing the pressure range into 100 intervals, the test set yielded approximately 4,500 evaluation points, providing a sufficiently rich basis for assessing surrogate accuracy.

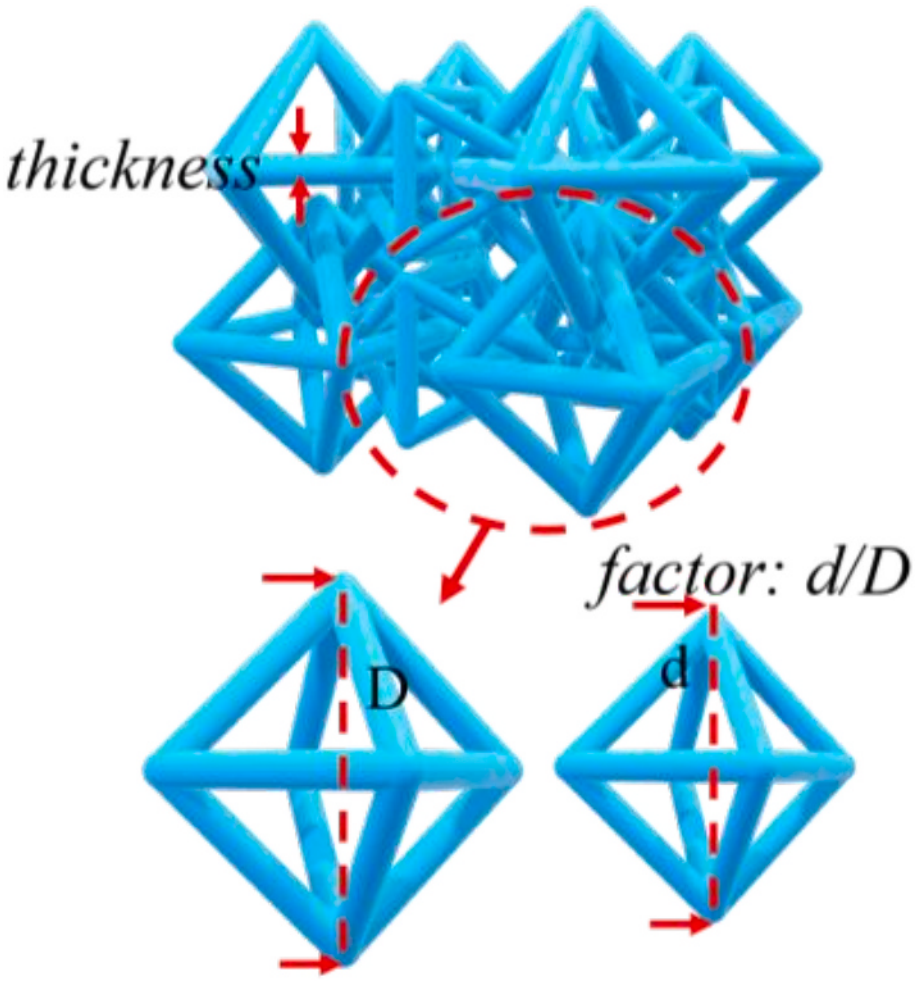

**Fig. 7.** Geometric parameterization of the tunable-stiffness structure.

On the test set, the calibrated RF surrogate achieves an F1-score of 0.875, with balanced precision (0.875) and recall (0.876). The confusion matrix in Fig. 8 indicates clear separation between feasible and infeasible stiffness-pressure responses across the discretized pressure domain, with substantially more true positives (2,936) than false predictions (422 false positives and 418 false negatives). This balanced performance suggests that the surrogate can identify feasible stiffness-pressure responses without a strong bias toward either overly conservative or overly permissive predictions, providing a reliable basis for subsequent likelihood-guided inverse design.

To further examine the structure of the surrogate likelihood predictions, Fig. 9(a) compares the distributions of the surrogate likelihood for all sampled designs generated by the inverse-design sampler, the target-satisfied subset, and the target-not-satisfied subset. The kernel density estimates show that target-satisfied designs are strongly concentrated in the high-likelihood region close to unity, whereas target-not-satisfied designs are more broadly distributed and more frequent in low-to-intermediate likelihood regions. This separation indicates that the surrogate likelihood provides a meaningful confidence ranking for candidate designs rather than weakly discriminative scores.

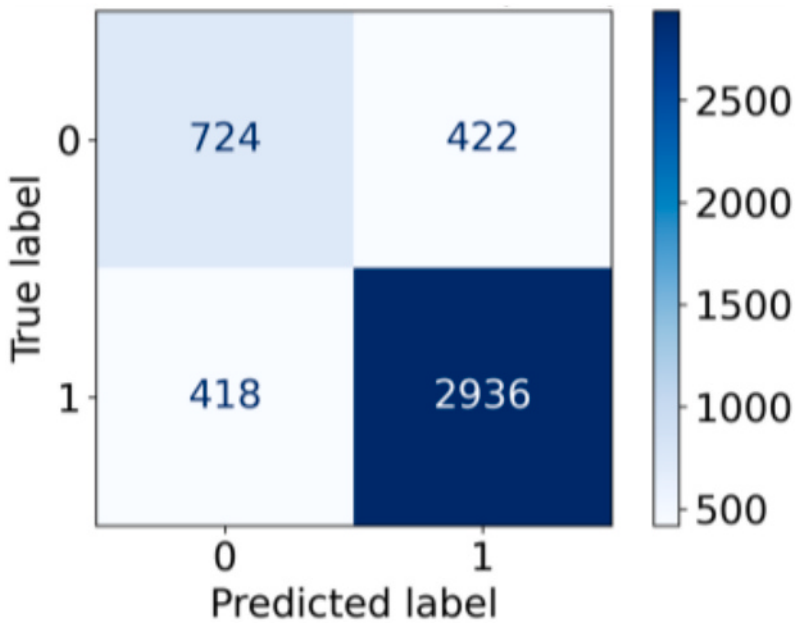

**Fig. 8.** Confusion matrix for stiffness-band feasibility classification on the test set.

Because the RF surrogate outputs a continuous likelihood score rather than only a binary feasibility label, the score is interpreted as a confidence measure for ranking candidate designs. This motivates likelihood-based filtering, in which sampling is biased toward high-likelihood regions to increase the probability of identifying evaluator-verified feasible designs.

For post hoc analysis, a threshold is introduced and applied to the evaluator score. The evaluator is an RF model trained and calibrated independently from the generator surrogate. Data splitting is performed at the geometry/design level rather than by randomly partitioning individual pressure points, and the evaluator uses held-out geometries that are not used by the generator surrogate for learning or candidate generation. This design-level separation reduces leakage risk and allows the evaluator score to provide an independent estimate of feasibility. Designs below the evaluator threshold are discarded, while retained designs are considered for further analysis. Increasing this threshold progressively prunes low-confidence candidates, yielding a tunable trade-off between broader exploration of uncertain regions and focused exploitation of high-confidence regions where surrogate predictions are most consistent with evaluator-verified feasibility.

To quantitatively assess the effect of the likelihood threshold $\tau_\psi$ on inverse design outcomes, we evaluate three metrics: selection rate, satisfaction rate, and average score, defined as follows:

$$\text{Selection Rate} = \frac{|D_{\psi \geqslant \tau_\psi}|}{|D|} \tag{6}$$

$$\text{Satisfaction Rate} = \frac{|D_{\psi \geqslant \tau_\psi} \cap D_{feas}|}{|D_{\psi \geqslant \tau_\psi}|} \tag{7}$$

$$\text{Average Score} = \frac{1}{|D_{\psi \geqslant \tau_\psi}|} \sum_{i=1}^{|D_{\psi \geqslant \tau_\psi}|} q_i \tag{8}$$

Here, $D$ denotes the full set of sampled designs generated by the inverse-design sampler, and $D_{\psi \geqslant \tau_\psi}$ denotes the subset retained after applying the evaluator-based threshold to $\psi(x)$. The feasible set $D_{feas}$ consists of designs whose evaluator-predicted overlap score $q_i$ exceeds $\tau_{success} = 0.95$. The score $q_i$ represents the evaluator-predicted overlap score of each retained design. The satisfaction rate measures the fraction of retained designs that fully satisfy the target criterion, while the average score provides a softer assessment that also accounts for partially satisfying cases.

Fig. 9(b) shows that the selection rate decreases monotonically with increasing $\tau_\psi$, reflecting the progressive removal of candidates with low evaluator-derived confidence. Notably, when $\tau_\psi = 0.8$, both the satisfaction rate and the average score reach unity, indicating that all retained designs satisfy the target stiffness range. This result suggests that sufficiently high thresholds effectively isolate a compact set of high-confidence, target-satisfying solutions.

Overall, the evaluator-based threshold provides a post hoc mechanism for ranking and filtering sampled designs, complementing the tree-box threshold used during proposal-space construction. Together, these two thresholds enable coarse-to-fine control of exploration and exploitation in inverse design: tree-box filtering restricts sampling to structurally plausible regions, while evaluator-based thresholding provides an independent feasibility check and focuses attention on high-confidence, target-satisfying designs.

### *3.1.2. Comparison with surrogate-based evolutionary inverse-design methods*

The proposed RF-guided inverse-design framework is compared with two representative surrogate-based evolutionary baselines: a genetic algorithm (GA) and covariance matrix adaptation evolution strategy (CMA-ES) [55–59]. These baselines are selected because they are widely used for surrogate-assisted inverse design in small-data settings and can operate directly on a fixed forward surrogate without target-specific retraining.

For a fair comparison, all methods are applied within the same design domain and optimize the same RF-derived likelihood objective:

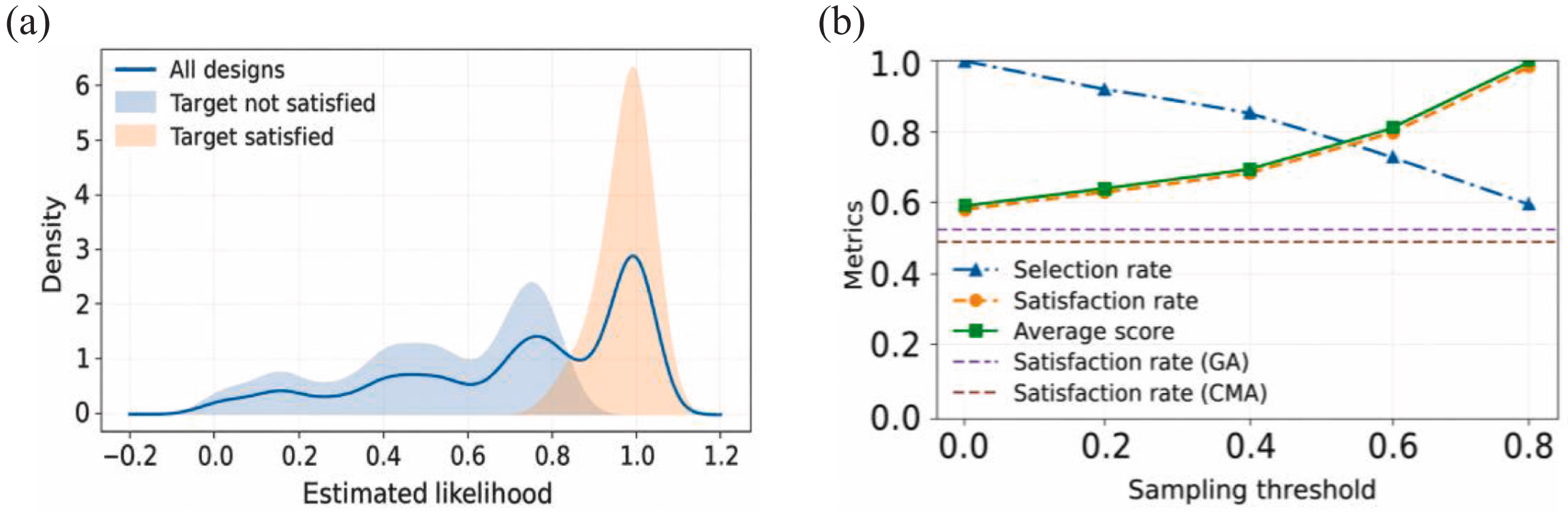

**Fig. 9.** Likelihood-based filtering and inverse-design performance: (a) KDE of the estimated likelihood for generated designs and (b) selection rate, satisfaction rate, and average score of RF-guided designs as functions of the evaluator-based threshold, with GA and CMA-ES shown for reference.

$$\max_x \sum_{z_i \in \Omega} f'(x, z_i) \tag{9}$$

where $\{z_i\}_{i=1}^{n}$ denotes the discretized pressure grid and $f'$ is the RF-predicted probability that design $x$ satisfies the target stiffness band at pressure $z_i$. Using the same surrogate and objective ensures that the observed performance differences mainly reflect the inverse-design mechanisms rather than differences in training data, design space, or optimization targets.

Fig. 9(b) compares the inverse-design outcomes of the proposed approach with GA and CMA-ES under the same forward surrogate and target specification. Candidate structures were filtered by the evaluator-based likelihood threshold and assessed over the prescribed 40–80 kPa pressure interval using a probability threshold of 0.8 and an overlap-score criterion of 0.95. Increasing the evaluator threshold progressively improves the satisfaction rate and average score of the retained RF-guided designs.

Fig. 10 shows that the RF-guided approach reaches high success rates and near-optimal overlap with fewer surrogate evaluations than GA and CMA-ES. These results indicate that the proposed sampling strategy more efficiently identifies high-overlap designs under limited evaluation budgets.

### 3.1.3. Ranking quality and feasible-region coverage

To complement the feasibility-based comparisons above, we further assess how effectively each inverse-design method ranks its generated candidates and how well it covers the feasible design space. In practical design workflows, only a limited number of top-ranked designs are typically fabricated or validated, making ranking quality as important as feasibility itself.

We quantify ranking performance using the Top-K precision, defined as

$$P_k = \frac{1}{K} \sum_{i=1}^{K} 1(\tau_i \geqslant \tau_{success}) \tag{10}$$

where $\tau_i$ denotes the evaluator-derived overlap score of the $i$ - th ranked design and $1(.)$ indicates whether the design satisfies the target stiffness band. This metric measures the fraction of truly feasible designs appearing among the Top-K candidates.

As shown in Fig. 11, the RF-guided inverse design consistently achieves the highest Top-K precision across all tested values (K = 5, 10, and 15) among the three inverse-design strategies, with substantially lower variance across runs. In contrast, GA exhibits moderate but unstable ranking performance, while CMA-ES performs worst and shows large run-to-run variability. These results indicate that the RF-based likelihood provides a reliable ordering of candidates, placing feasible designs near the top of the ranked list.

To explain this ranking advantage, Fig. 12 visualizes the evaluator-estimated likelihood field over the thickness-factor design space.

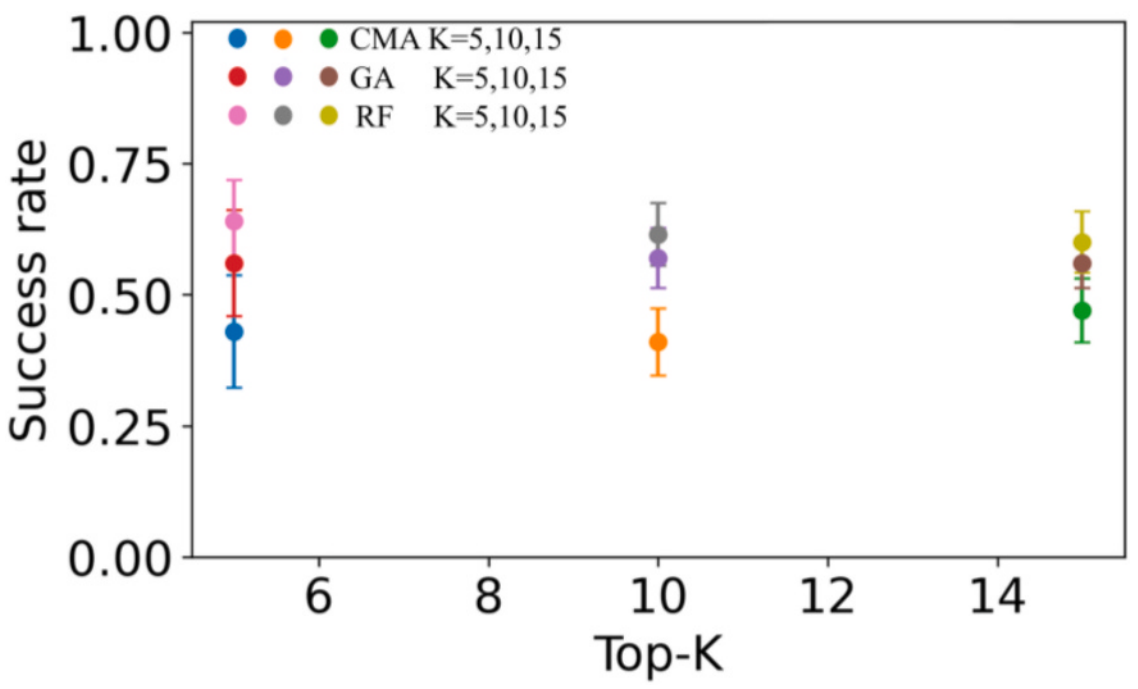

**Fig. 11.** Top-K ranking performance of inverse-design methods.

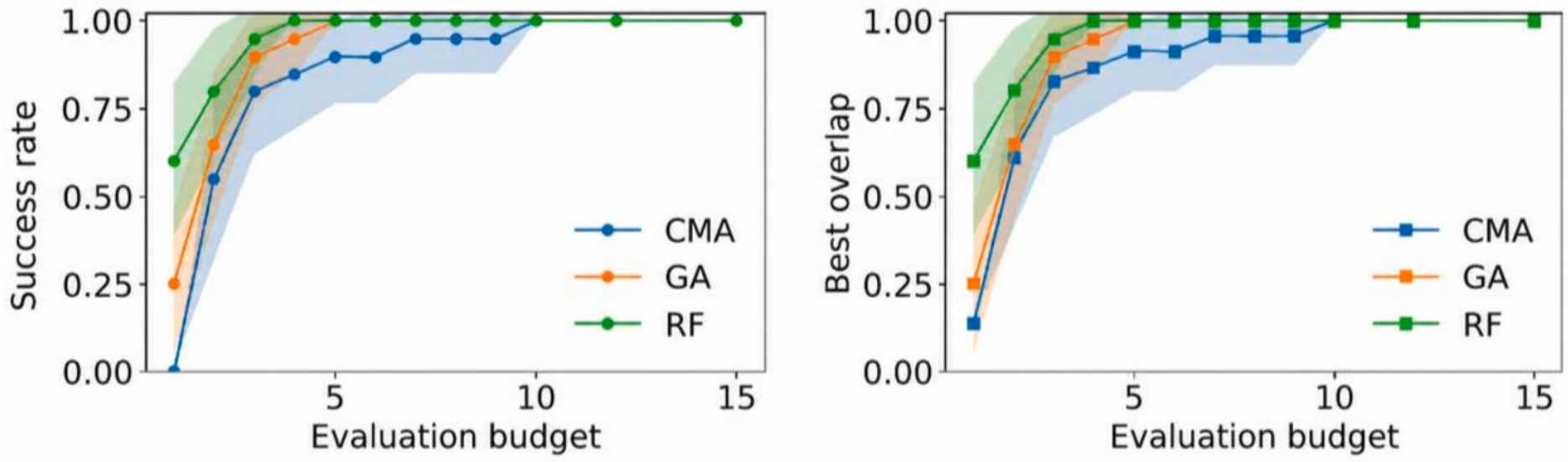

**Fig. 10.** Convergence behavior of inverse-design strategies under limited evaluation budgets.

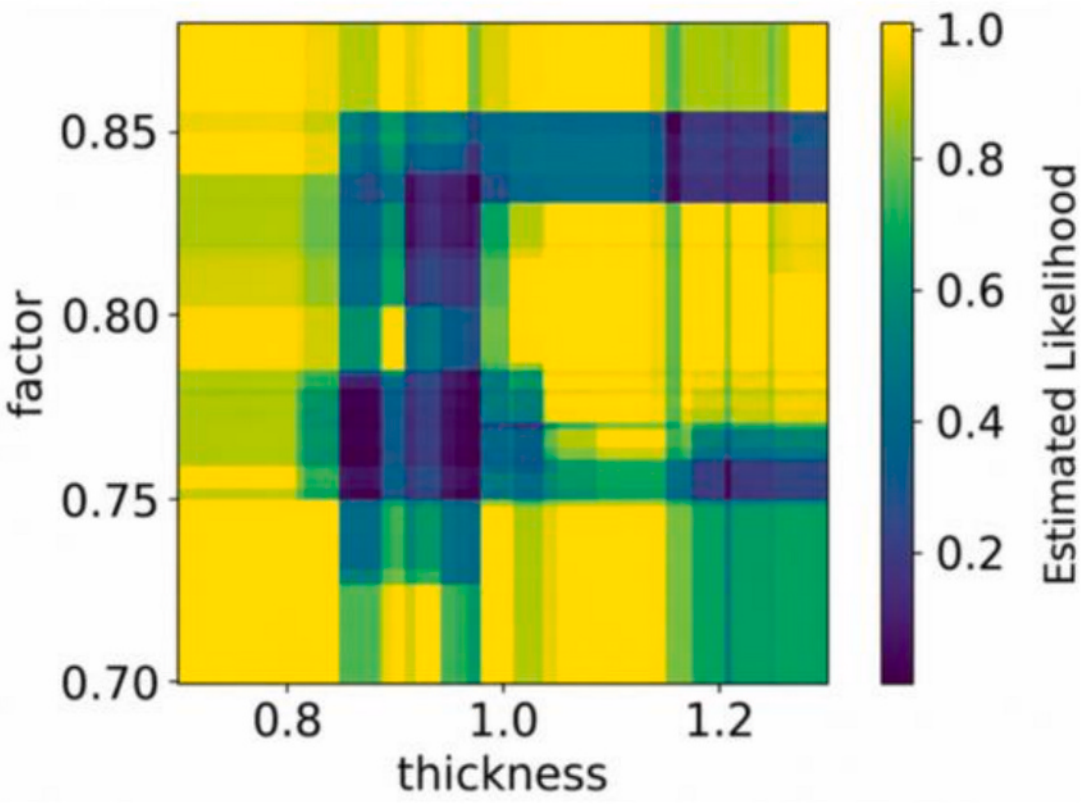

**Fig. 12.** Evaluator-estimated likelihood field over the thickness-factor design space.

Rather than forming a smooth or diffuse surface, the RF surrogate produces a distinctly partitioned, axis-aligned structure with extended high-likelihood regions separated by sharp boundaries. This structure reflects the decision logic learned by the RF and indicates systematic sensitivity to geometric parameters rather than noisy or spatially inconsistent predictions.

This structured likelihood landscape directly supports robust ranking because feasible designs cluster within large, coherent high-likelihood regions. In contrast, GA and CMA-ES lack an explicit confidence model and therefore cannot exploit such sharply delineated feasibility boundaries, leading to weaker ranking quality and higher variability.

We further compare feasible-region coverage under a fixed evaluation budget ($B = 150$ surrogate queries per seed), as shown in Fig. 13. All inverse-design methods are repeated using 20 independent random seeds under the same parameter bounds and evaluation budget. Duplicate candidates are removed by rounding the design variables to eight decimal places and retaining only unique geometries. Feasibility is assessed by the independent RF evaluator using the same probability threshold of 0.8 and the same overlap-score success criterion of 0.95 over the prescribed 40–80 kPa pressure interval. Under this common statistical protocol, the RF-guided approach recovers a large and diverse feasible set ($n = 1325$), forming multiple well-separated clusters across the design domain. This indicates that the learned likelihood captures the global structure of the feasible manifold and supports exploration across multiple viable subregions.

Under the same fixed evaluation budget ($B = 150$ surrogate queries per seed), 20-seed repetition protocol, duplicate-removal rule, and evaluator-based feasibility criterion, the RF-guided approach recovers the largest feasible set ($n = 1325$) and spans multiple regions across the design domain. In contrast, GA ($n = 116$) and CMA-ES ($n = 102$) recover substantially fewer feasible samples, with more limited and less continuous coverage. Although all three methods identify feasible designs in several similar regions, the greater sample count and broader continuity of the RF-guided contours indicate more effective feasible-region coverage under the same computational budget and counting procedure.

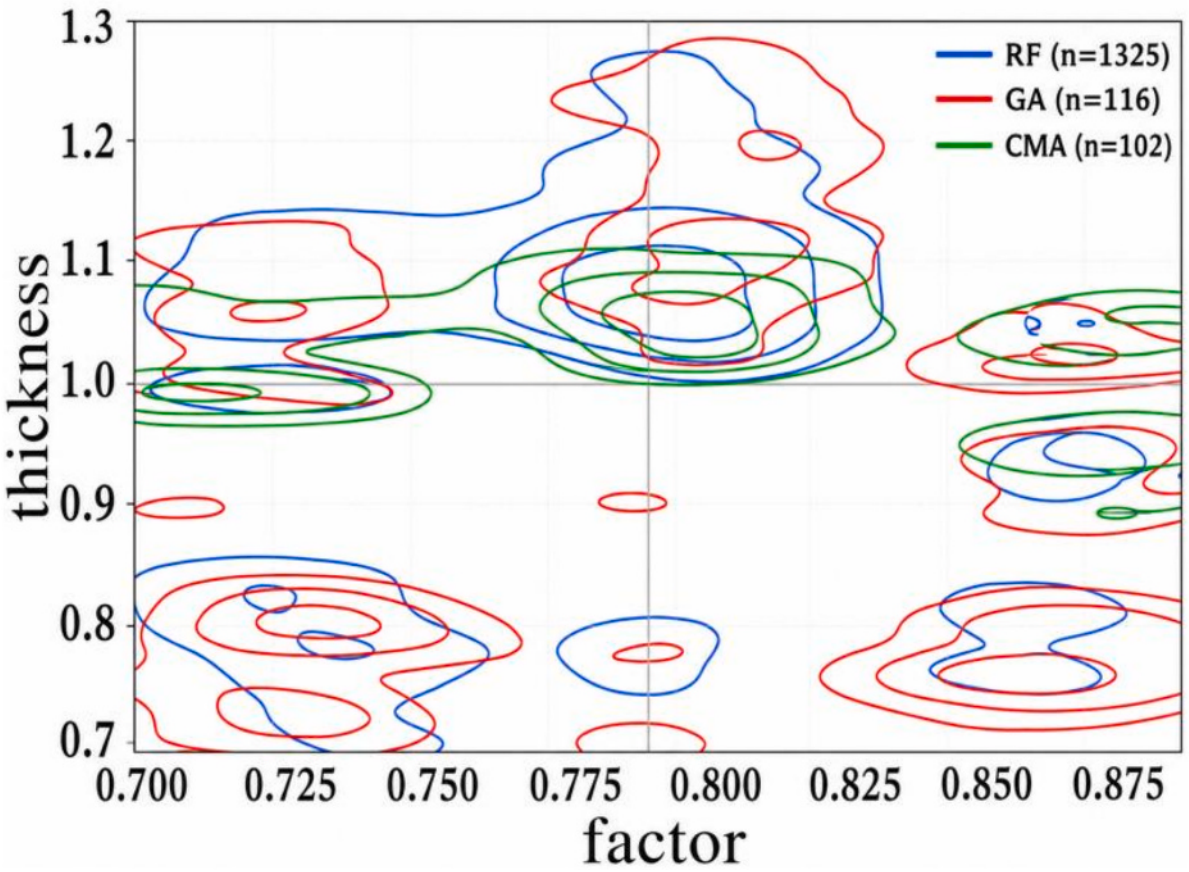

**Fig. 13.** Feasible-region coverage in the thickness-factor design space under a fixed evaluation budget.

Finally, the top three candidate designs ranked by RF-estimated likelihood were validated using full FE simulations (Fig. 14). The stiffness-pressure responses of all selected designs fall within the prescribed target band, confirming that the high-likelihood RF predictions are consistent with high-fidelity FE evaluations.

## *3.2. Model-based interpretation of target-band accessibility*

This section analyzes the RF-predicted target-band accessibility using PDP, SHAP dependence, and SHAP interaction analyses. These model-based interpretations quantify the global, local, and coupled effects of thickness, factor, and pressure on the likelihood of satisfying the prescribed stiffness band.

### *3.2.1. Effects of thickness, factor, and pressure on stiffness accessibility*

To interpret the RF-guided inverse-design results and identify parameter ranges associated with higher target-band accessibility, we analyze the one-dimensional partial dependence profiles (PDPs) of thickness, factor, and pressure (Fig. 15). These profiles quantify how each variable affects the predicted likelihood of satisfying the prescribed stiffness band.

Fig. 15(a) reveals a high-likelihood region at small thickness values (0.75–0.8), where the predicted likelihood reaches its maximum. As thickness increases, the likelihood decreases sharply and remains low over a broad intermediate range (0.8–1.05), indicating that intermediate strut diameters are less favorable for accessing the prescribed stiffness band. At larger thickness (1.08–1.16), the likelihood increases again to a moderate level, suggesting partial recovery of target-band accessibility. This non-monotonic trend indicates that relatively thin lattice configurations are most favorable, while larger-thickness designs can also support band access to some extent. In contrast, intermediate thicknesses show consistently reduced likelihood, possibly reflecting an unfavorable balance between local compliance and load-transfer capacity under confinement [60].

The factor PDP (Fig. 15(b)) exhibits two favorable target-band accessibility regions at low factor values (0.7–0.72) and high factor values (0.85–0.89). These regions are separated by a broad low-likelihood interval (0.73–0.84). This multimodal response suggests that target-band accessibility is sensitive to the relative size ratio between interlocking particles and that only specific factor ranges support favorable confinement-induced contact configurations with the high-factor region showing a more sustained likelihood plateau [61].

The pressure PDP (Fig. 15(c)) is evaluated within the prescribed design pressure range of 40–80 kPa. Unlike the thickness and factor profiles, the pressure response exhibits only limited variation in predicted likelihood over this range. This weak non-monotonic dependence suggests that, once the structure is already within a sufficiently confined regime, further pressure increases do not necessarily improve target-band accessibility. Instead, pressure acts as a secondary tuning variable within the 40–80 kPa range, whereas geometric parameters play a more decisive role in determining whether the activated contact network satisfies the prescribed stiffness band.

### *3.2.2. Interaction and SHAP analysis of target-band accessibility*

Although the one-dimensional PDPs identify the average influence of each parameter, they do not fully capture how geometric variables act together under confinement. Two-dimensional partial dependence maps were further analyzed to identify favorable and unfavorable regions in the design space.

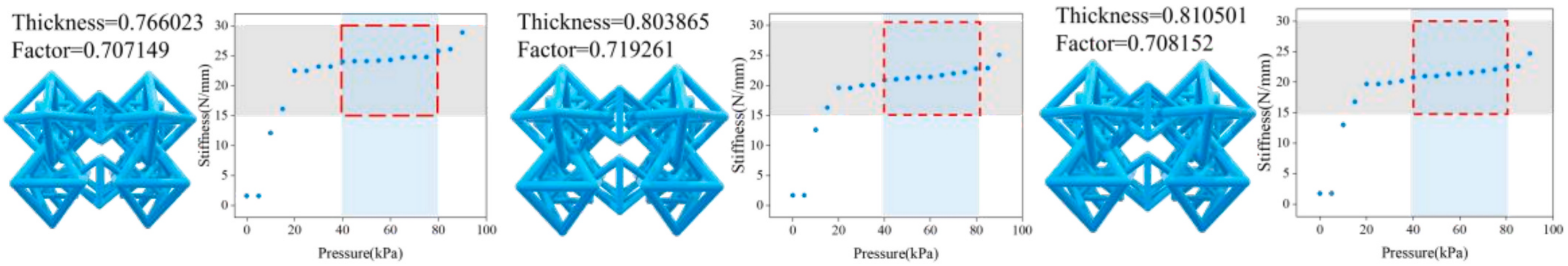

**Fig. 14.** FE validation of the top three RF-ranked designs under the target stiffness-pressure band.

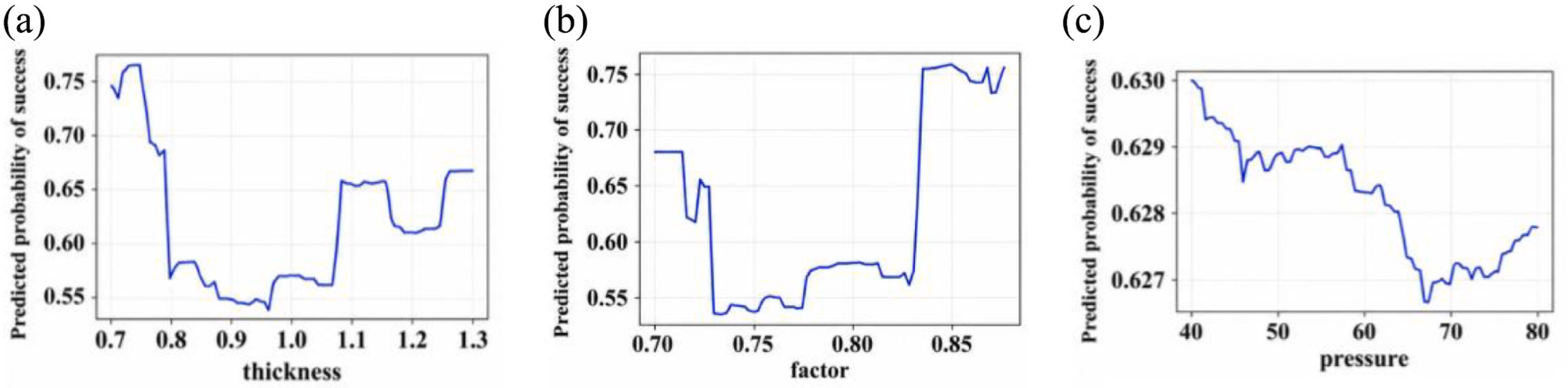

**Fig. 15.** One-dimensional partial dependence plots showing the effects of (a) thickness, (b) factor, and (c) pressure on the predicted probability of success, defined as achieving the target stiffness range within the prescribed pressure band.

The thickness-factor interaction map (Fig. 16(a)) identifies the main favorable and unfavorable geometric regimes. A pronounced low-likelihood region appears at intermediate factor values, particularly around 0.74–0.82, across a broad range of thickness values. In contrast, higher likelihood values occur near the lower and upper factor bounds, especially around 0.70–0.72 and 0.84–0.88. The high-factor region maintains relatively high likelihood over a wide thickness range, suggesting that larger relative particle-size ratios provide more robust access to the prescribed stiffness band. Thickness further modulates this response, with intermediate thickness values combined with intermediate factor values producing the least favorable region.

The factor-pressure and thickness-pressure maps (Figs. 16(b,c)) further clarify the role of pressure within the prescribed 40–80 kPa confinement window. Both maps exhibit nearly vertical bands of predicted likelihood, showing that pressure variation has only a limited marginal effect on target-band probability within this range. In Fig. 16(b), the response is governed mainly by factor, with lower likelihood at intermediate factor values and higher likelihood near the lower and upper factor bounds. In Fig. 16(c), the response is governed mainly by thickness: high likelihood is observed at relatively small thickness values, whereas a broad low-likelihood band appears at intermediate thicknesses of approximately 0.85–1.05. This low-likelihood band persists across the full pressure window, indicating that increasing pressure within 40–80 kPa does not substantially improve access to the prescribed target band when geometric conditions are unfavorable. At larger thickness values, the likelihood partially recovers but remains lower than that observed in the thin-thickness region.

These interaction maps suggest that, within the selected 40–80 kPa target-window classifier, target-band accessibility is governed primarily by geometry rather than by residual pressure variation. However, because PDP-based interaction maps represent global averaged responses, it is necessary to examine whether the same trends are also reflected at the level of individual designs. For this purpose, SHAP dependence plots are used to provide sample-level attribution evidence.

Consistent with the pressure-related PDP and interaction maps, the SHAP-pressure dependence (Fig. 17(a)) shows that SHAP values remain clustered close to zero across the 40–80 kPa range, without a clear monotonic trend or activation threshold. This indicates that pressure contributes only weakly to sample-level variations once the structures are evaluated within the selected confinement window.

In contrast, the SHAP-factor dependence (Fig. 17(b)) exhibits a strong non-monotonic pattern. Positive contributions occur at both low factor values (0.70–0.72) and high factor values (0.84–0.88), whereas intermediate values (0.74–0.82) are mainly associated with negative contributions. This agrees with the favorable and unfavorable factor regions identified in the PDP and interaction maps. The strongest positive SHAP values occur in the high-factor region, confirming that factor is a key geometric discriminator for the target-band classifier within the prescribed pressure window.

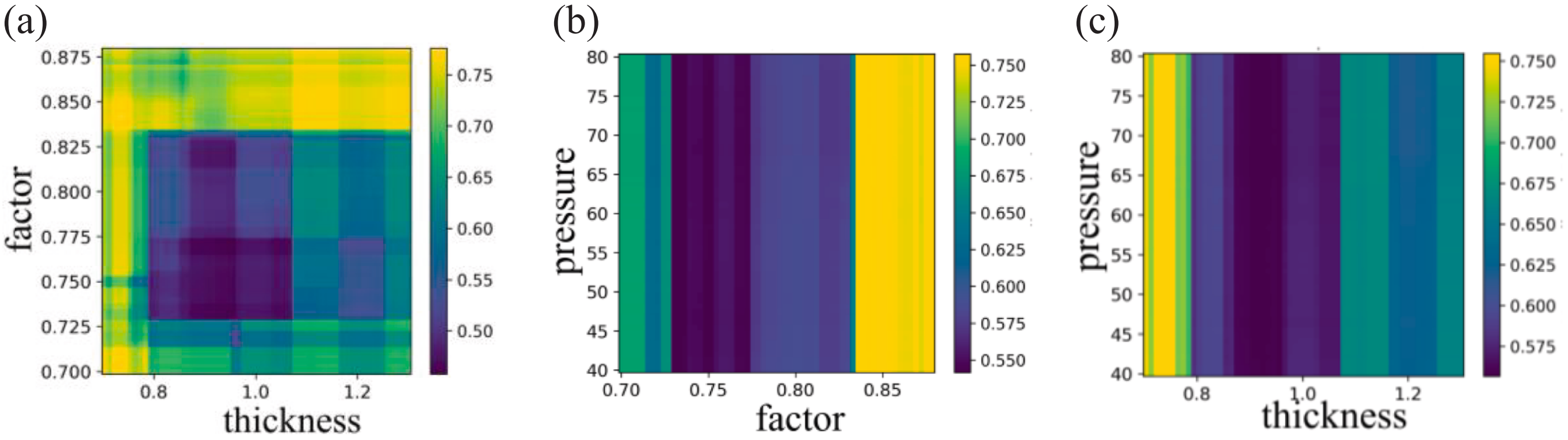

**Fig. 16.** Two-dimensional partial dependence plots for (a) thickness-factor, (b) factor-pressure, and (c) thickness-pressure interactions.

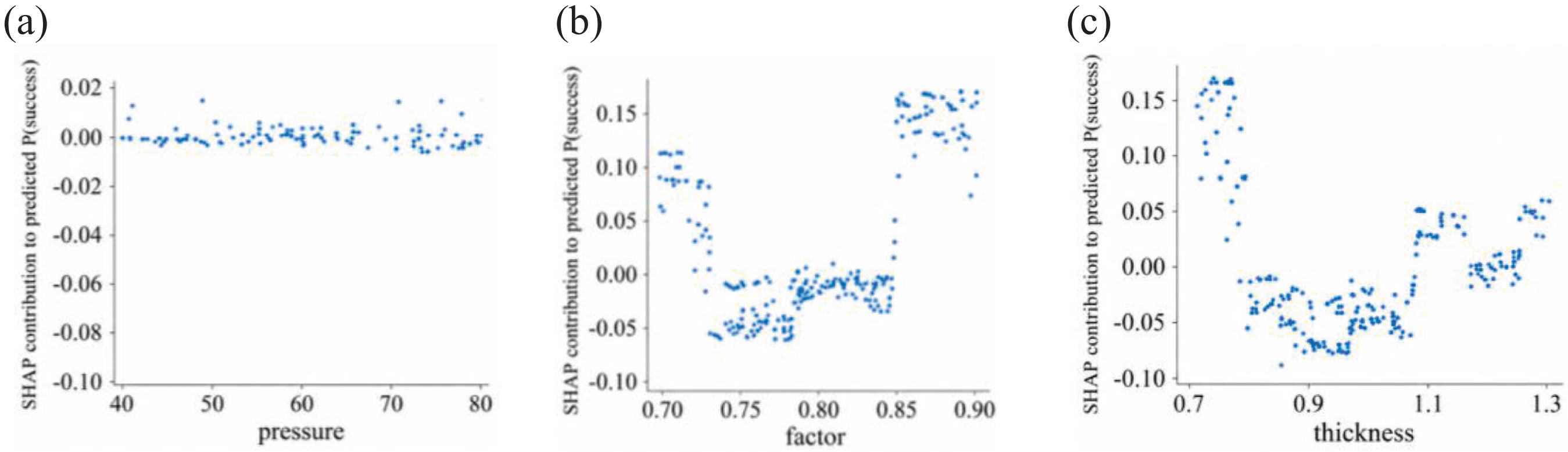

**Fig. 17.** SHAP dependence plots show the contributions of (a) pressure within the 40–80 kPa target pressure band, (b) factor, and (c) thickness to the predicted probability of success.

Similarly, the SHAP-thickness dependence (Fig. 17(c)) shows a pronounced non-monotonic contribution pattern. For the target-band classifier, thin architectures, approximately 0.72–0.78 mm, exhibit strongly positive SHAP values, indicating that this thickness range substantially increases the predicted likelihood of satisfying the prescribed stiffness band. Intermediate thickness values, approximately 0.82–1.05 mm, are mainly associated with negative SHAP values. At larger thickness values, particularly above approximately 1.08 mm, SHAP values become positive again, although with a smaller magnitude than in the thin-thickness region, suggesting partial recovery of load-transfer capability in thicker configurations.

Overall, the global interaction maps and local SHAP attributions support a consistent physical interpretation. Within the prescribed 40–80 kPa target-band classification window, pressure mainly acts as a secondary tuning variable for target-band accessibility, while thickness and factor define the principal accessible and inaccessible regions of the prescribed stiffness window. Thus, within the selected post-jamming pressure window, pressure mainly maintains the activated contact state, whereas thickness and factor determine whether the response falls within the prescribed stiffness window.

### *3.2.3. Regime-specific mechanisms of stiffness activation*

Unlike the preceding sections, which focused on target-band accessibility within the prescribed 40–80 kPa pressure window, this subsection considers the stiffness response over the full pressure range and resolves it into low-, intermediate-, and high-stiffness regimes. This band-resolved analysis avoids averaging over mechanically distinct configurations and clarifies how confinement, geometry, and interlocking regulate transitions between stiffness states. Details of the band definition and evaluation procedure are provided in Appendix C.

As shown in Fig. 18(a), pressure governs transitions between stiffness regimes over the full pressure range in a threshold-like manner. In the low-stiffness regime, feasibility remains high at low pressures but collapses abruptly at approximately 15–20 kPa, indicating that pressure primarily acts as a jamming trigger rather than as a continuous tuning parameter. Once this threshold is exceeded, the mid-stiffness regime becomes accessible, while the high-stiffness regime rises sharply after activation and then saturates into a broad plateau. These trends confirm that pressure primarily determines when a structure enters or exits a stiffness regime, rather than continuously modulating stiffness within a given regime.

Once pressure-induced activation occurs, thickness becomes a key geometric parameter governing the stability of different stiffness regimes. As shown in Fig. 18(b), the regime-specific optimum differs from the thin-thickness region identified for the target-band classifier. The predicted high-stiffness feasibility rises sharply and forms a broad high-feasibility plateau, suggesting that this thickness range provides a favorable balance between structural compliance and load-transfer capacity and enables the confined assembly to develop stable load-bearing pathways. In contrast, thinner configurations show mixed responses: the low- and mid-stiffness regimes remain competitive at small thickness values, while high-stiffness feasibility decreases markedly around 0.80–0.86 mm. For larger thickness values, particularly above approximately 1.10 mm, high-stiffness feasibility declines and the response shifts progressively toward intermediate- and low-stiffness regimes. This indicates that excessive thickness may reduce access to the high-stiffness state. Overall, the thickness-resolved PDP indicates that pressure controls activation, whereas thickness determines which stiffness regime becomes mechanically favorable after activation.

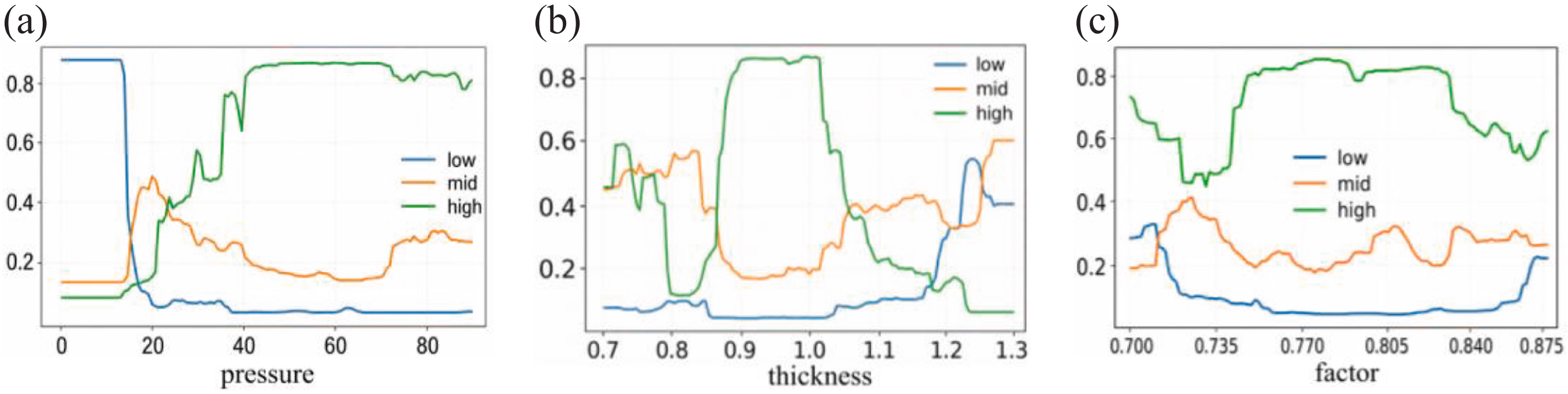

**Fig. 18.** Partial dependence plots for (a) pressure, (b) thickness, and (c) factor, resolved into low-, mid-, and high-stiffness regimes.

The factor-dependent PDP in Fig. 18(c) further clarifies the role of relative particle-size ratio in determining stiffness-regime stability. For the high-stiffness regime, the most favorable factor range shifts to an intermediate-to-high window, approximately 0.74–0.83, where the predicted feasibility remains elevated and forms a plateau. In contrast, around factor values of approximately 0.71–0.73, high-stiffness feasibility decreases while the mid-stiffness regime becomes more prominent, indicating a transition toward partially developed load-transfer states. At larger factor values, particularly above approximately 0.84, high-stiffness feasibility gradually declines and the response shifts toward intermediate- and low-stiffness regimes. These trends indicate that factor does not increase stiffness monotonically; instead, it defines a favorable geometric window in which the high-stiffness regime is more readily accessible.

These regime-specific trends are further supported by the SHAP feature-importance analysis in Fig. 19. Across all three stiffness regimes, pressure exhibits the highest importance in the regime-resolved analysis, indicating that confinement is the key variable distinguishing transitions among stiffness regimes over the full pressure range. In the low-stiffness regime, pressure shows the largest contribution, while thickness and factor also contribute but with smaller importance values, suggesting that geometry plays a secondary role in the weakly confined state. In the mid-stiffness regime, importance values become more balanced, although pressure remains the largest contributor, followed by thickness and factor. This suggests that the intermediate regime reflects a mixed response governed by both confinement and geometry. In the high-stiffness regime, pressure and thickness exhibit the largest importance values, indicating that access to the high-stiffness state depends mainly on sufficient confinement and appropriate structural geometry. Compared with pressure and thickness, factor contributes less to regime separation and mainly refines the accessible geometric window after activation.

The evolution from weakly coupled to strongly coupled control is further revealed by the SHAP interaction maps in Fig. 20. In the low-stiffness regime, interaction strengths remain relatively weak, indicating that pressure, thickness, and factor contribute largely through individual effects, although weak coupling with pressure is already present. In the mid-stiffness regime, interactions become more evident, particularly for the thickness-factor and thickness-pressure pairs, suggesting that partial jamming introduces cooperative effects between geometry and confinement. In the high-stiffness regime, interaction magnitudes increase substantially, with the strongest coupling observed between thickness and pressure, followed by moderate interactions involving factor. This indicates that once a highly connected load-bearing network is formed, stiffness is governed not only by individual parameter effects but also by how confinement interacts with geometric features to stabilize load-transfer pathways.

Finally, Fig. 21 summarizes representative inverse-designed solutions in the thickness-factor design plane. The selected designs occupy distinct regions of the parameter space, indicating that different mechanical objectives correspond to different combinations of strut thickness and relative particle size. Soft or lightweight solutions are mainly located toward the lower-factor side, whereas the stiffest solutions tend to appear within a moderate-to-high factor window combined with moderate thicknesses, rather than simply at the highest factor values. Designs with more stable stiffness across pressure are located away from the most extreme parameter bounds, indicating that moderate geometric combinations may help reduce sensitivity to pressure-induced variations. These representative solutions provide a design-level visualization of the relationships between geometry and mechanical performance identified by the RF-based inverse-design framework.

### *3.3. Zonal stiffness design for calcaneal off-loading*

As an application-oriented demonstration for adaptive insole design, the proposed framework is applied to zonal stiffness design for calcaneal off-loading. The increasing prevalence of diabetic foot complications motivates insole architectures capable of reducing localized stresses beneath the calcaneal tuberosity. Prior studies have shown that radially graded stiffness, rather than uniform cushioning, can more effectively regulate internal soft-tissue stress distributions [62,63]. Building on the graded-stiffness concept reported by Zhang et al. [64] for heel off-loading, we use the calcaneal region as an application-oriented demonstration and partition the heel region into three concentric zones (Fig. 22), each assigned a distinct target stiffness to promote controlled load redistribution. Using the proposed RF-based inverse-design framework, these prescribed zonal stiffness targets can be realized by multiple feasible structural configurations, enabling flexibility in architectural selection while remaining compatible with practical insole design constraints. Details of the screening criteria and geometric bounds are provided in Appendix D.

Fig. 22 summarizes the mechanical responses of the three concentric heel zones and confirms the intended stiffness gradient. The inner zone exhibits the lowest force response and energy absorption, indicating a compliant region capable of accommodating local deformation beneath the calcaneal tuberosity and attenuating stress transmission to deeper soft tissues. In contrast, the middle and outer zones show progressively increased stiffness, reflected by steeper force-displacement slopes and higher energy absorption. This inward-to-outward mechanical hierarchy suggests that the compliant central region provides local off-loading, while the stiffer peripheral regions provide structural support and guide load transfer toward surrounding tissues.

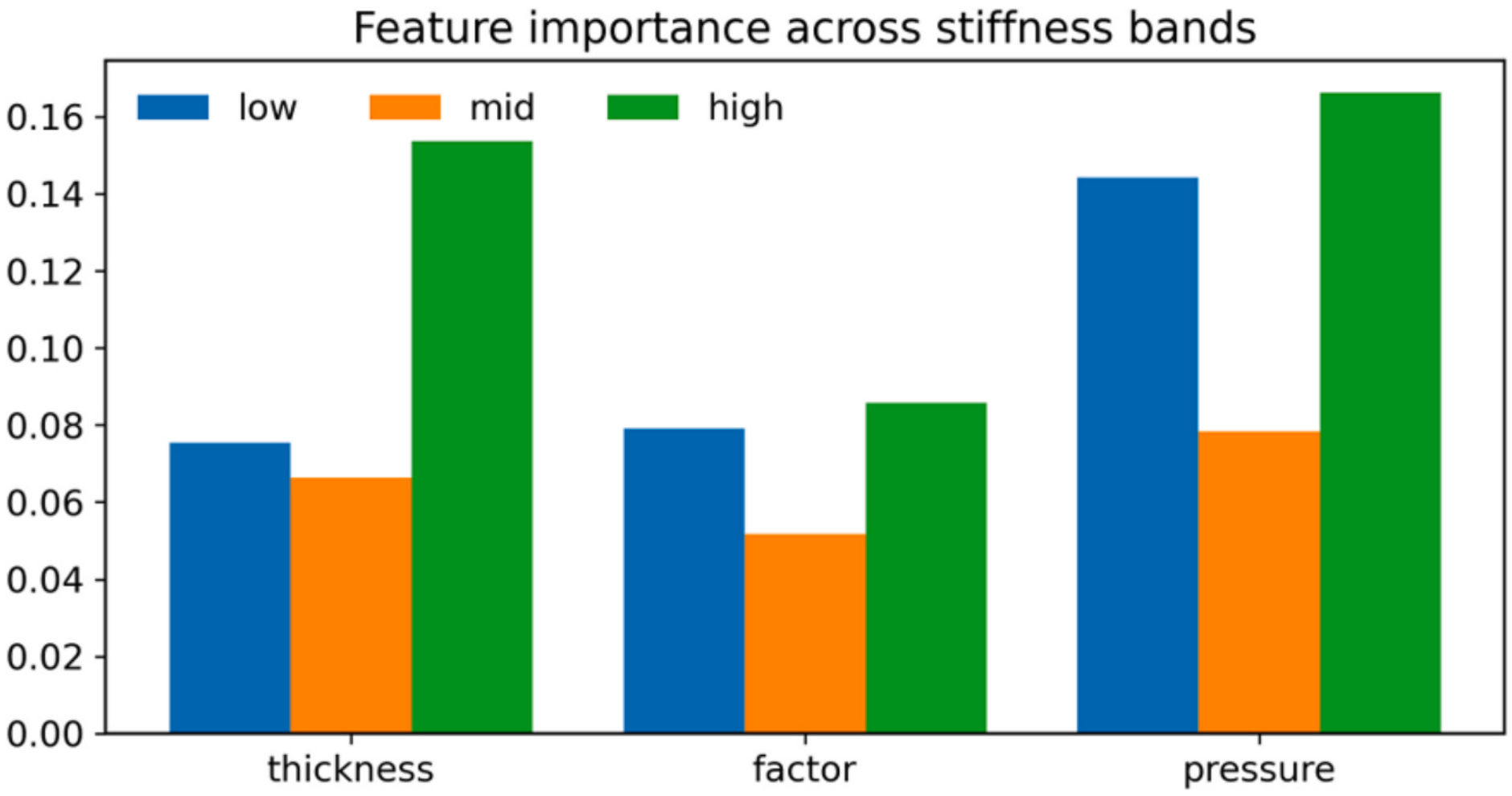

**Fig. 19.** SHAP feature importance across stiffness regimes.

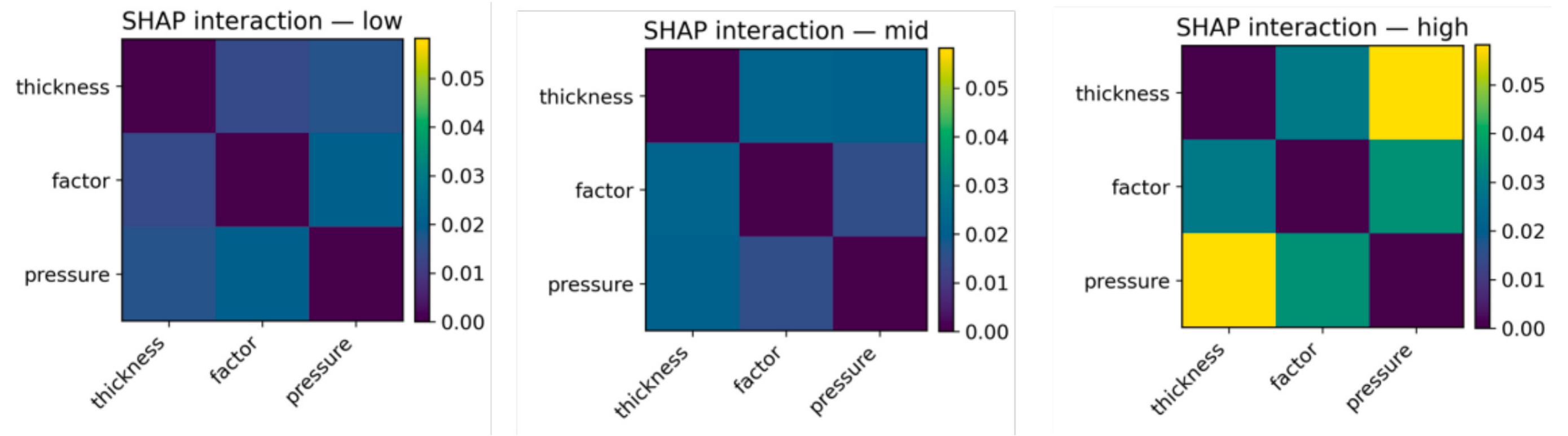

**Fig. 20.** SHAP interaction strengths across stiffness bands.

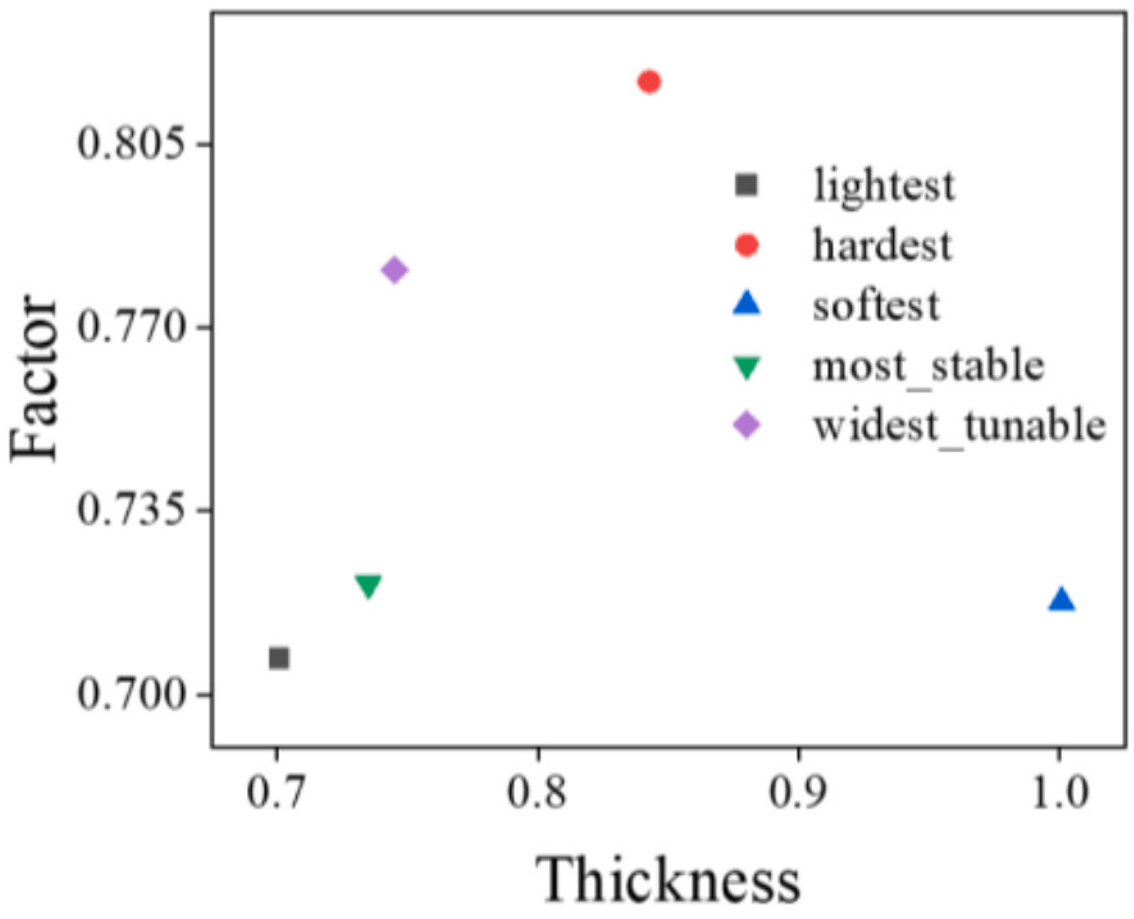

**Fig. 21.** Distribution of representative inverse-designed solutions.

The normalized metrics in Fig. 23 provide quantitative validation of this load-sharing mechanism. All quantities are scaled to enable direct comparison across zones, with definitions provided in Appendix D. The outer zone shows the highest mean and peak forces, confirming its role as the primary load-bearing region. The middle zone exhibits an intermediate response and, among candidates satisfying the target stiffness band, provides elevated specific energy absorption, making it suitable as a transition region that combines support and buffering. The inner zone consistently shows the lowest force response and energy absorption, further supporting its designation as a low-load protective region. Together, Figs. 22 and 23 show that the zonal stiffness design redistributes load away from the calcaneal prominence toward surrounding support regions, consistent with established principles in therapeutic insole design.

To link the observed zonal mechanical responses to their microstructural origins, Fig. 24 visualizes the inter-particle contact networks formed within each heel zone after confinement. Clear differences in contact density and spatial connectivity are observed among the three zones. In the inner zone, contacts are relatively sparse and mainly appear as localized clusters, indicating limited load-transfer pathways and a more compliant response. The middle zone exhibits a more distributed contact pattern, but the network remains only partially connected, consistent with its intermediate force response and energy-buffering role. In contrast, the outer zone shows the densest and most spatially continuous contact network, with contacts distributed across a larger portion of the particle assembly. This connected network provides multiple load-transmission pathways and explains the higher mean and peak forces observed in the outer zone. In jammed granular systems, macroscopic stiffness is closely linked to the density and connectivity of inter-particle contacts, which govern microscale load transmission [65]. Therefore, the zonal differences in contact-network formation provide a microstructural explanation for the designed stiffness hierarchy: the inner zone remains compliant for local off-loading, the middle zone provides transitional support and buffering, and the outer zone serves as the primary load-bearing region.

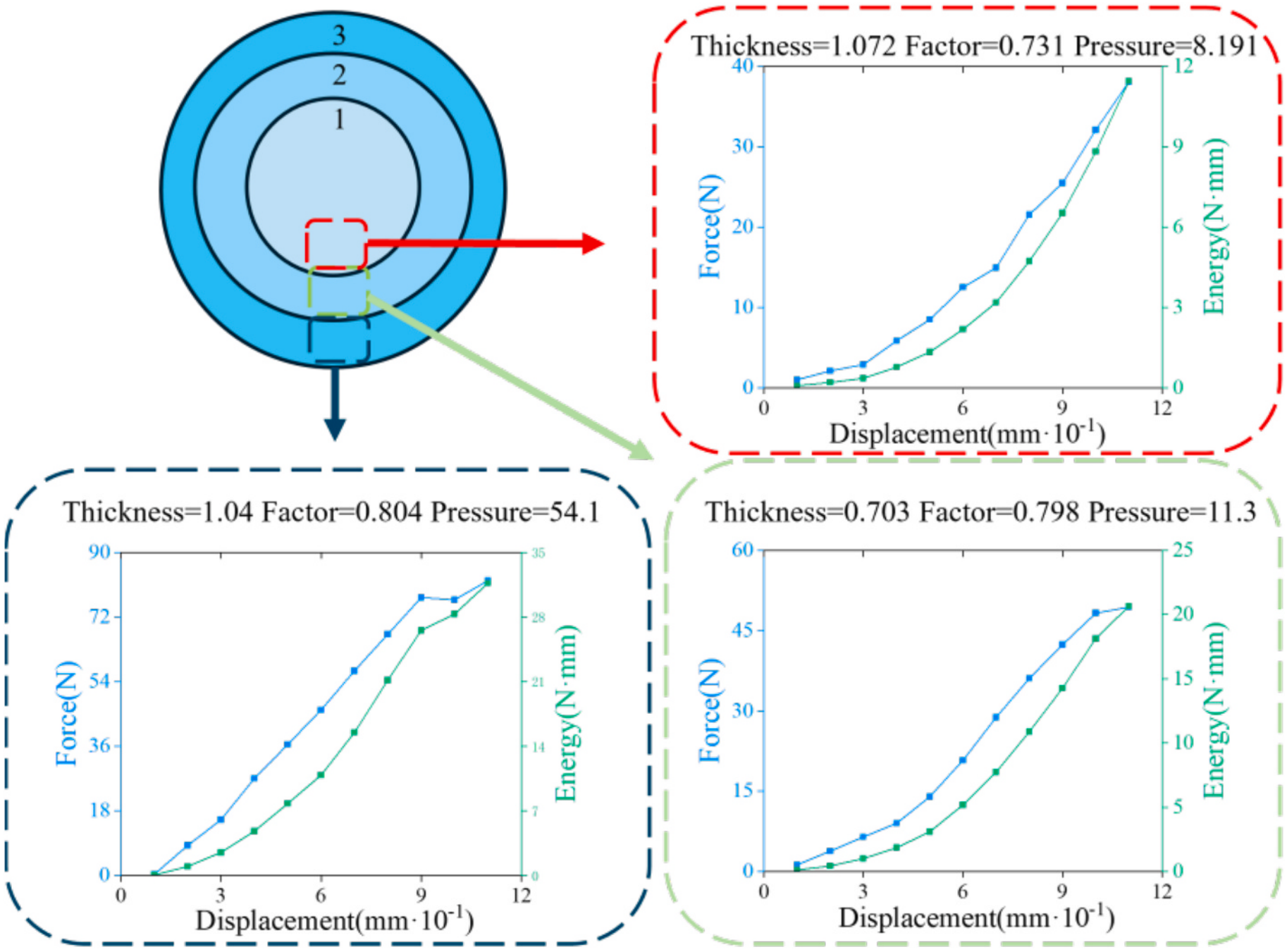

**Fig. 22.** Insole-design demonstration for calcaneal off-loading using zonal stiffness regulation.

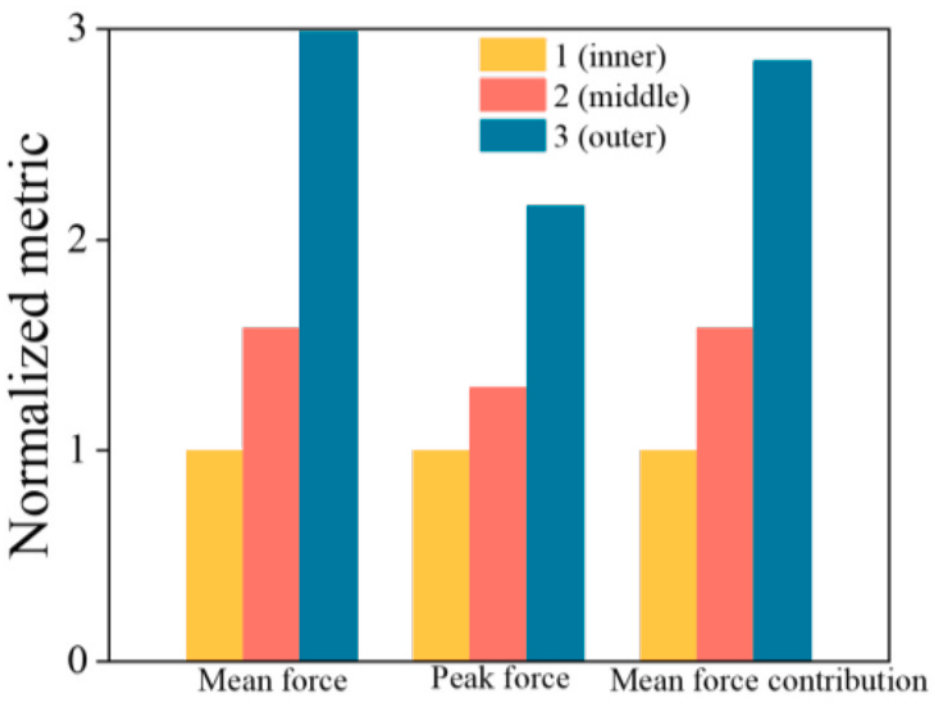

**Fig. 23.** Normalized load-sharing metrics for the insole-design demonstration across concentric heel zones.

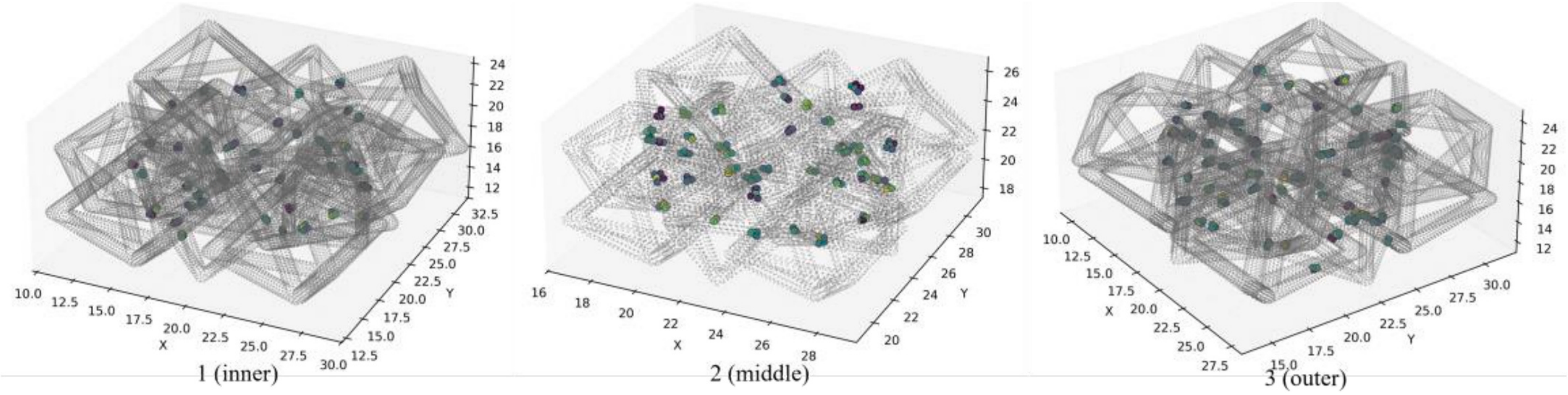

**Fig. 24.** Inter-particle contact networks in the insole-design demonstration across concentric heel zones under confinement.

### 3.4. Mechanisms of confinement-induced stiffening in interlocking particles

Building on the previous section, which highlighted the central role of confining pressure in stiffness modulation, we next examine the underlying physical mechanisms using FE analysis. The analysis focuses on how pressure regulates contact formation, particle rearrangement, and force transmission within the interlocking assemblies.

The evolution of the total number of inter-particle contacts under different confining pressures is shown in Fig. 25(a). In all cases, contacts increase rapidly at the onset of loading and subsequently approach a quasi-steady state as the system evolves toward a jammed configuration. Increasing confinement from 20 to 80 kPa accelerates contact accumulation and produces a substantially higher saturated contact count, indicating stronger and more persistent interlocking. By contrast, at 10 kPa the assembly remains weakly jammed, with fewer contacts that are readily lost during deformation. These trends show that confining pressure strongly regulates contact activation and persistence, providing a direct microstructural basis for the stiffness modulation observed at the macroscopic level. Notably, the reduced sensitivity of contact count beyond approximately 20 kPa mirrors the saturation behavior predicted by the inverse-design model, indicating consistency between data-driven predictions and physics-based simulations.

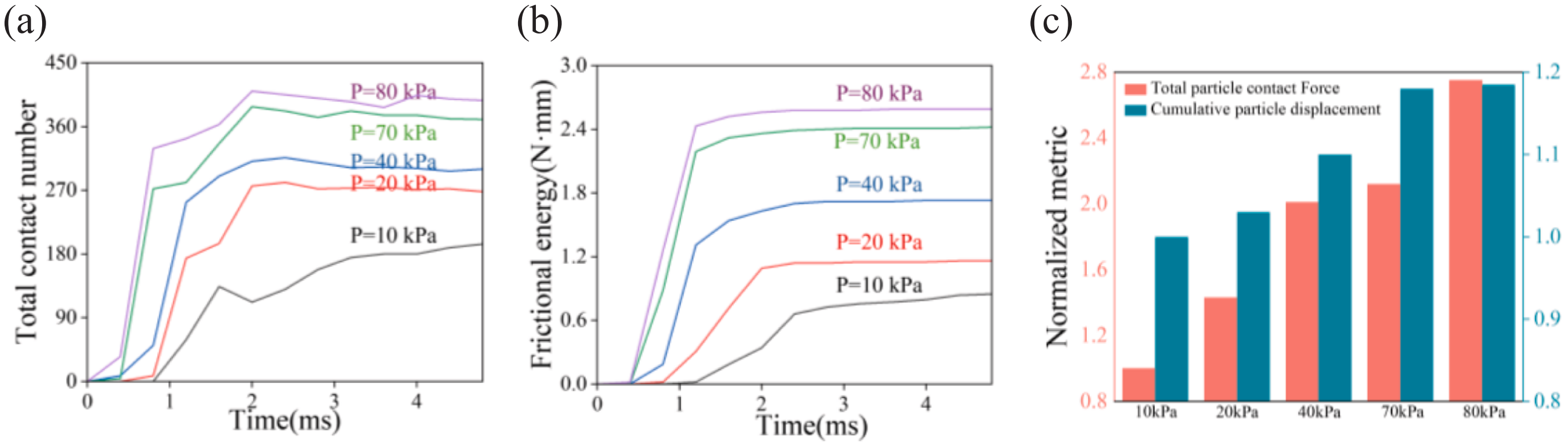

**Fig. 25.** Pressure-induced evolution of (a) total contact number, (b) frictional energy, and (c) particle-scale metrics.

The temporal evolution of cumulative frictional energy under different confining pressures is presented in Fig. 25(b). For all pressure levels, frictional energy remains negligible at early stages, rises sharply during particle rearrangement and sliding as jamming develops, and eventually reaches a plateau once large-scale rearrangements are arrested. Higher confinement yields both a faster rise and a higher saturation level of frictional energy, consistent with increased contact density and larger normal forces. At 10 kPa, the low plateau reflects a marginally jammed state in which contacts readily slip, whereas pressures of 20 kPa and above produce substantially higher and more stable dissipation levels, indicating a mechanically stable interlocking network.

Fig. 25(c) further quantifies confinement effects by comparing cumulative particle displacement and total inter-particle contact force at fixed pressure levels. Cumulative displacement increases with confining pressure, indicating that stronger confinement allows more extensive particle rearrangement before a mechanically stable jammed state is established, thereby facilitating gap closure and formation of load-bearing geometries. In parallel, total contact force increases monotonically with pressure, reflecting the combined influence of a larger contact population and larger normal forces. At low pressure (10 kPa), both displacement and contact force remain limited, consistent with a loosely constrained configuration that cannot sustain a robust load-bearing network. Between 20 and 40 kPa, both metrics increase markedly, signaling formation of a well-developed interlocking structure. At higher pressures, cumulative displacement changes only marginally, whereas total contact force continues to increase, indicating that additional pressure primarily reinforces existing contacts rather than inducing further reorganization. This observation suggests that the mechanical response depends on both the development of contact networks and the extent of particle rearrangement, rather than either mechanism alone.

The macroscopic consequences of these microstructural changes are reflected in the compressive responses shown in Fig. 26(a). In these simulations, compression is applied by fixing the lower platen and imposing displacement-controlled downward motion on the upper platen over a 0–5 mm displacement range, while the membrane-particle contact settings and pressure-loading procedure follow the FE model described above. Structures equilibrated under higher confinement exhibit substantially greater compressive forces, whereas the unconfined case supports only a very small force over the same displacement range, as shown by the force-displacement curves. Even modest confinement in the range of 10–20 kPa produces a pronounced increase in force response, corresponding to the emergence of an effective interlocking network. Force levels continue to rise with pressure, although the increment between 70 and 80 kPa becomes moderate, indicating the onset of a saturation regime. A similar trend is observed for energy absorption (Fig. 26(b)): it is negligible in the unconfined state, increases sharply during the transition to a mechanically functional interlocked state, and continues to grow with pressure but with diminishing increments at the highest confinement levels.

Fig. 26(c) compares stiffness, peak force, and absorbed energy across confinement levels. Stiffness increases steeply from 0 to approximately 40 kPa and then gradually levels off, indicating that the jammed contact network is largely established at intermediate pressures and that further confinement produces only incremental stiffening. Peak force increases more gradually, reflecting enhanced load-bearing capacity of the increasingly constrained network. Absorbed energy increases across the entire pressure range because higher confinement elevates the overall force level and maintains more stable load transfer over the compression displacement, although incremental gains diminish once the contact network is fully developed. These results indicate that structural stiffness is governed by the balance between contact formation and particle mobility during jamming.

Finally, Fig. 27 visualizes the evolution of internal stress fields during compression for structures equilibrated at 0 and 80 kPa. Without confinement, stresses remain sparse and highly localized, indicating isolated contact paths and largely independent particle deformation. This fragmented stress distribution is consistent with the negligible stiffness, low peak force, and minimal energy absorption observed in the unconfined case. By contrast, under 80 kPa confinement, a dense and spatially connected stress network emerges from the onset of loading. As compression proceeds, high-stress regions percolate through the interlocking lattice, forming continuous compressive and shear force chains that span the assembly. These force-bearing pathways stabilize the structure, suppress relative particle sliding, and enable higher load capacity by distributing stresses across a percolated contact network. The sustained and broadly distributed stress field reflects the increased contact density and elevated normal forces identified above, providing mechanistic evidence that confining pressure drives the transition from an unjammed assembly to a fully interlocked, load-bearing architecture. These observations also suggest that the development of the interlocked network depends on the balance between contact formation and particle rearrangement, offering a possible physical interpretation for the non-monotonic influence of geometric parameters identified by the data-driven analysis.

## 4. Conclusion

In this work, we present an interpretable, physics-informed inverse-design framework for tunable-stiffness interlocking structures under prescribed confinement. By integrating FE simulations, a calibrated RF surrogate, likelihood-guided exploration, and post-screening, the proposed framework enables efficient inverse design in small-data regimes without requiring a separately trained inverse model or large-scale generative optimization. The main conclusions are summarized as

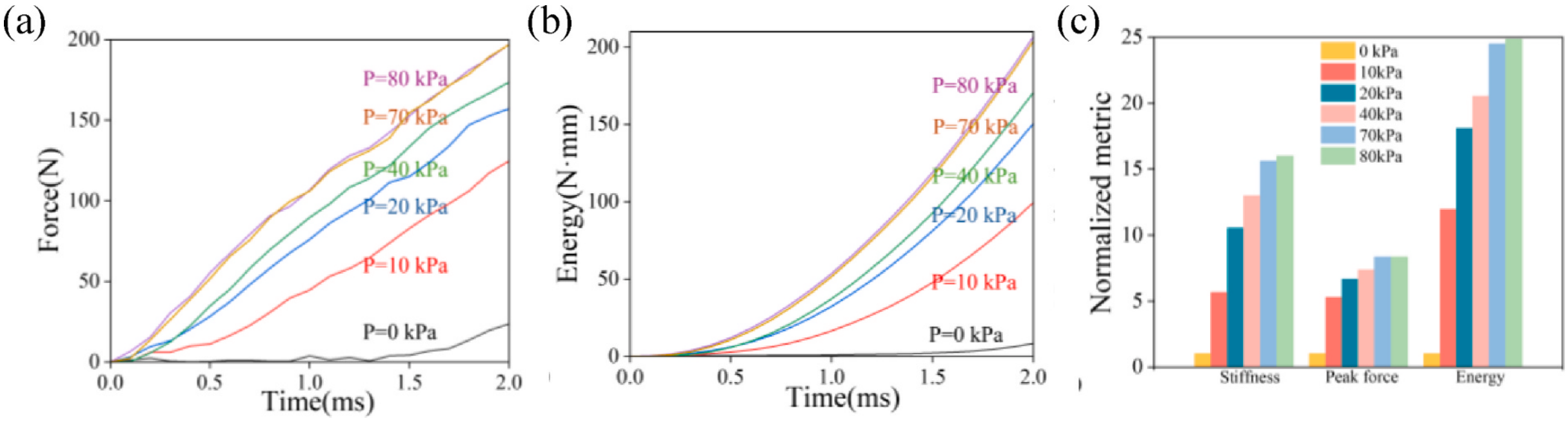

**Fig. 26.** Effects of confining pressure on (a) compressive force evolution, (b) energy absorption, and (c) normalized mechanical metrics.

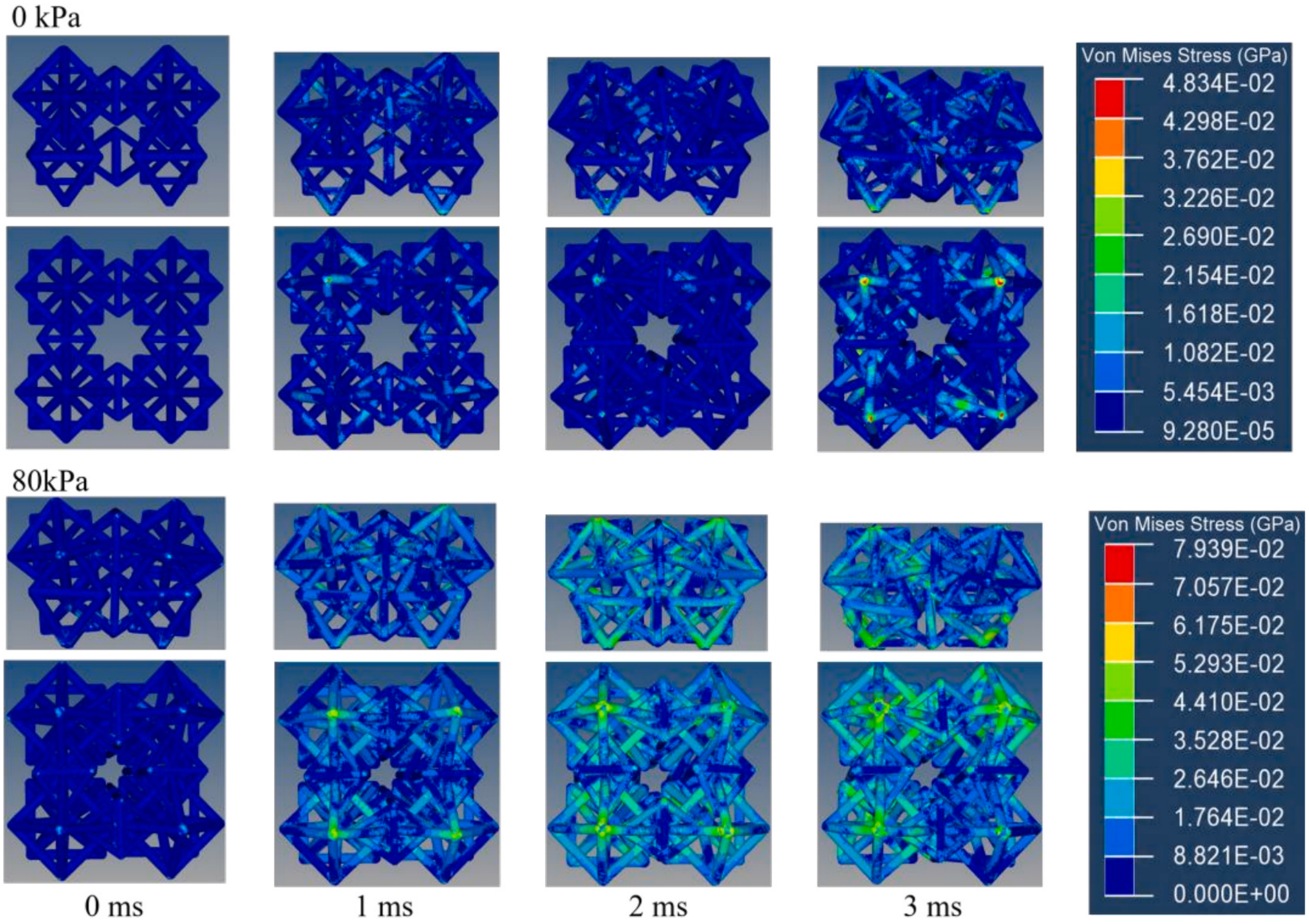

**Fig. 27.** Temporal evolution of internal stress distributions at 0 and 80 kPa confinement.

follows:

1. A calibrated RF surrogate accurately predicts stiffness-band feasibility over prescribed pressure ranges and enables efficient inverse design through likelihood-guided feasibility evaluation. Compared with GA and CMA-ES under identical evaluation budgets, the proposed strategy identifies a larger number of diverse feasible designs.
2. Feature-importance and interpretability analyses reveal that the relative contributions of pressure and geometry depend on the design objective and pressure range. Pressure primarily governs the transition from unjammed to jammed states, whereas geometric parameters determine the resulting load-bearing capability and stiffness.
3. FE simulations reveal that increasing confinement promotes contact activation, particle rearrangement, frictional dissipation, and the formation of connected stress-bearing pathways, providing the physical mechanism underlying the observed improvements in stiffness, peak force, and energy absorption.
4. The proposed framework is demonstrated through zonal stiffness design for calcaneal off-loading, showing its capability to translate target mechanical requirements into multiple feasible structural configurations with physical interpretability.

Overall, this work establishes an efficient and interpretable inverse-design strategy for pressure-regulated adaptive mechanical structures. The framework provides a practical route for designing variable-stiffness systems in applications such as wearable devices, soft robotics, adaptive manipulation, and impact protection. Although the present study focuses on binary feasibility within a prescribed pressure range, future work will extend the framework to multi-band pressure requirements, multi-objective inverse design, and further improve the interpretability of the inverse-design framework through complementary data-driven modelling strategies.

## CRediT authorship contribution statement

**Jiawen Xu:** Writing – original draft, Software, Methodology, Investigation, Data curation. **Guohui Wang:** Writing – review & editing. **Run Lin:** Resources. **Oana R Ghita:** Writing – review & editing. **Xijin Hua:** Writing – review & editing, Validation.

## Declaration of competing interest

The authors declare that they have no known competing financial interests or personal relationships that could have appeared to influence the work reported in this paper.

## Acknowledgements

This work was supported by the Royal Society, UK [grant number RG\R1\251639 and IES\R3\243317], China Scholarship Council and University of Exeter PhD Scholarships). This project has also received funding from the European Union's Horizon Europe research and innovation programme under the Marie Skłodowska-Curie grant agreement No 101210542. For the purpose of open access, the author has applied a Creative Commons Attribution (CC BY) licence to any Author Accepted Manuscript version arising from this submission.

## Appendix A. Supplementary data

Supplementary data to this article can be found online at https://doi.org/10.1016/j.matdes.2026.116788.

## Data availability

Data will be made available on request.